\RequirePackage{fix-cm}
\documentclass[10pt,letterpaper]{article}
\usepackage[T1]{fontenc}
\usepackage{times}
\usepackage[scaled=0.92]{helvet}
\usepackage{amsmath,amssymb,mathtools,amsthm,bm}
\usepackage{graphicx,booktabs,array,multirow,tabularx}
\usepackage{algorithm,algorithmic}
\usepackage{microtype}
\usepackage[numbers,square,sort&compress]{natbib}
\usepackage{wcgt-preprint}
\usepackage[hyperfootnotes=false]{hyperref}
\newcommand{\AuthorMetadata}{Zijing Niu, Fanghui Sun, Yongzheng Lu, Yan Zou, Junjun Wu, Ying Ma}
\newcommand{\AuthorNames}{%
  Zijing Niu\textsuperscript{1}\quad
  Fanghui Sun\textsuperscript{1}\quad
  Yongzheng Lu\textsuperscript{1}\quad
  Yan Zou\textsuperscript{1}\quad
  Junjun Wu\textsuperscript{1}\quad
  Ying Ma\textsuperscript{1,\textdagger}}
\newcommand{\AuthorAffiliations}{\textsuperscript{1}Harbin Institute of Technology}
\newcommand{\StudentDomain}{stu.hit.edu.cn}
\newcommand{\HitDomain}{hit.edu.cn}
\newcommand{\AuthorContact}{%
  \mbox{$\{$\email{niuzijing}{\StudentDomain}, \email{24B903068}{\StudentDomain},
    \email{23b903066}{\StudentDomain}, \email{24b903069}{\StudentDomain}$\}$@\StudentDomain}%
  \qquad
  \mbox{$\{$\email{sunfanghui}{\HitDomain}, \email{y.ma}{\HitDomain}$\}$@\HitDomain}}
\newcommand{\AuthorNote}{%
  \begingroup
    \renewcommand{\thefootnote}{\textdagger}%
    \footnotetext{\small\,Corresponding author.}%
  \endgroup}

\newcommand{\PaperTitle}{Learning How Classes Vary for Continual Generalized Category Discovery}
\newcommand{\PaperKeywords}{Continual generalized category discovery, class-incremental learning, covariance estimation, transfer learning}
\hypersetup{
  pdftitle={\PaperTitle},
  pdfauthor={\AuthorMetadata},
  pdfsubject={Within-Class Geometry Transfer for continual generalized category discovery},
  pdfkeywords={\PaperKeywords},
  bookmarksnumbered=true,bookmarksopen=true,bookmarksopenlevel=1,
  colorlinks=true,linkcolor=Link,citecolor=Link,urlcolor=Link
}
\DeclareMathOperator{\tr}{tr}
\DeclareMathOperator{\diag}{diag}
\DeclareMathOperator{\Cov}{Cov}
\newtheorem{theorem}{Theorem}
\newtheorem{proposition}{Proposition}
\newtheorem{lemma}{Lemma}

\begin{document}
\ifdefined\pdfminorversion\pdfminorversion=7\fi
\twocolumn[%
\begin{@twocolumnfalse}
  \preprinttitle{Learning How Classes Vary\\for Continual Generalized Category Discovery}
\end{@twocolumnfalse}
]
\thispagestyle{opening}
\AuthorNote
\begin{preprintabstract}
  In continual generalized category discovery, even a correctly identified group of novel examples may capture little of the variation that later instances will exhibit. Can a model anticipate this variation when it first stores the class in memory? We find that variation absent from the initial examples often recurs within other classes, but differences between classes can obscure it. We propose Within-Class Geometry Transfer (WCGT), which learns shared patterns of variation within labeled base classes and adapts their contribution to the evidence available for each novel class. We show that the transferred covariance determines the relative variances along directions unobserved at discovery, enabling the model to distinguish examples equally far from a class center by how well their directions match the expected variation. Across four benchmarks, WCGT improves novel-class recognition and progressively widens its lead in overall accuracy, outperforming the strongest baseline by 4.86 percentage points on average at the final stage.

\end{preprintabstract}

\section{Introduction}\label{sec:1}

In continual generalized category discovery (C-GCD), a model first learns from labeled base classes. It then receives unlabeled batches containing both old and new classes and must recognize previously seen classes while discovering new ones~\citep{r1}. Recent work has focused on distinguishing old from new examples~\citep{r2} and coordinating discovery and memory during training~\citep{r3}. We ask a different question. \emph{When a model first stores a novel class, can it anticipate variation absent from the initial examples and use it to recognize other members of the class later?}

\begin{figure}[t]
  \centering
  \includegraphics[width=\columnwidth]{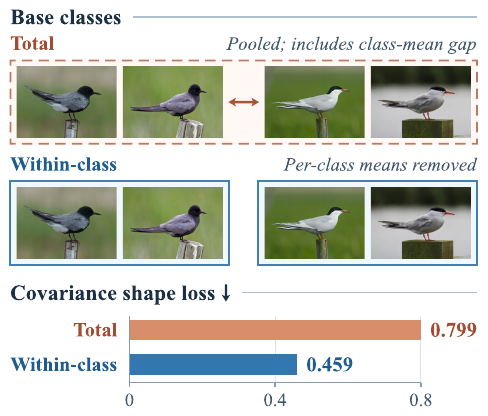}
  \caption{Motivation. Pooling two tern species counts differences between species as part of the total variation (top). Centering each species separately isolates variation within species (middle). Across 120 novel classes from four datasets, within-class covariance predicts variation along directions missing from the initial examples more accurately than total covariance (bottom).}
  \label{fig:1}
\end{figure}

Even perfectly grouped examples may capture little of the variation within a novel class. Using ground-truth labels, we selected ten examples per class. On average, the span of their centered features explained only 13.00\% of the feature variance among the remaining members of that class. If variation recurs across classes, the model could draw on past observations to predict what these examples miss.

Differences between classes, however, can obscure such patterns. In Figure~\ref{fig:1}, two tern species differ in plumage even in similar poses. Pooling their images can therefore overstate how much plumage varies within either species. We center each base class separately to estimate the within-class covariance. We find that it predicts variation along unobserved directions in novel classes more accurately than the total covariance.

We propose \emph{Within-Class Geometry Transfer} (WCGT), which combines a novel class's empirical covariance with the shared covariance when first storing the class. \mbox{To calibrate} transfer strength, we simulate limited observations on base classes and evaluate predictions on held-out examples of the same classes. We prove that along directions unobserved at discovery, transfer strength controls only the overall scale of variation, while the shared covariance determines the relative variances. When a novel instance and an old example lie at similar distances from the novel class center, the model can favor the one whose direction better matches the expected variation. Across four benchmarks, WCGT improves mean novel-class accuracy at every stage.

Our contributions are threefold.
\begin{itemize}
  \item \textbf{Insight.} We quantify how much within-class variation the initial examples miss and show that other classes can help predict it.
  \item \textbf{Method.} WCGT adapts the weight of the shared covariance to the evidence available when storing each novel class.
  \item \textbf{Theory.} We explain how transfer reorders novel and old examples and derive a lower bound on how many novel instances overtake an old example.
\end{itemize}

\section{Related Work}\label{sec:2}

\textbf{Discovery and memory.}
Generalized category discovery requires a model to recognize labeled categories and discover new ones in unlabeled data~\citep{r14}. In the continual setting, a class discovered in one batch can reappear in later batches. MetaGCD simulates successive increments during training~\citep{r24}. PromptCCD represents past classes with a pool of Gaussian mixture prompts~\citep{r25}, while Happy addresses prediction bias toward previously seen classes~\citep{r1}. VB-CGCD models class distributions with variational inference~\citep{r2}. More recently, DYDM has separated the training objectives for discovery and memory~\citep{r3}, and GOAL and VC-CGCD have studied how to organize the feature space for incoming classes~\citep{r26,r27}. Even if a model groups the arriving examples perfectly, it must still decide how much variation to expect around each newly estimated center.

\textbf{Estimating class distributions from limited data.}
Transductive few-shot classification uses unlabeled examples to refine class distributions through soft assignments~\citep{r4}. In few-shot class-incremental learning, \citet{r5} transfer covariance information from similar classes. Two closely related approaches address on-the-fly category discovery. AGE adapts shrinkage toward a global covariance to the number of samples~\citep{r6}, and DP-BOA estimates a prior covariance scale from pooled within-class scatter~\citep{r7}. WCGT learns how strongly to transfer a shared within-class covariance by holding out entire base classes, then applies it to groups discovered without labels. We study which variations this covariance predicts beyond the observed span. Drawing on open-set recognition~\citep{r9} and class-specific rejection rules~\citep{r10}, we also ask which changes in recognition require a change in the ordering of examples.

\begin{figure*}[t]
  \centering
  \includegraphics[width=\textwidth]{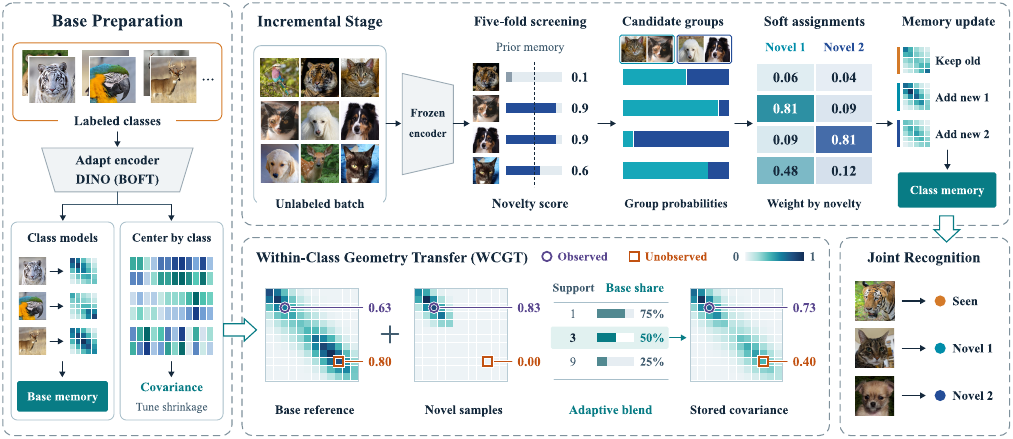}
  \caption{Within-Class Geometry Transfer. The base stage (left) supplies a shared covariance and a transfer strength. At each incremental stage (top right), the sum of the soft memberships of a novel class determines how much it borrows from the base classes. The three heatmaps below illustrate how the shared covariance adjusts the variance along an observed direction (purple circle) and supplies an estimate along an unobserved direction (orange square).}
  \label{fig:2}
\end{figure*}

\section{Within-Class Geometry Transfer}\label{sec:3}

We adapt a feature encoder on the labeled base data $S_0$ and then freeze it. Each subsequent unlabeled batch $U_t$ mixes old classes $\mathcal H_{t-1}$ with novel classes $\mathcal N_t$. Given $K_t=|\mathcal N_t|$, WCGT must discover the novel classes and recognize all classes seen so far. It stores one Gaussian per class (Figure~\ref{fig:2}, Algorithm~\ref{alg:1}). The current examples determine a novel class's center. To estimate how its members may vary around that center, WCGT also draws on the base classes.

\subsection{Learning Transferable Within-Class Variation}\label{sec:3.1}

Total covariance includes differences between class centers. To isolate within-class variation, we subtract each base class mean from its members' features and apply Ledoit--Wolf shrinkage~\citep{r11} to the pooled residuals, obtaining $C_W$.

Let $r_{ik}$ be the membership weight of feature $x_i\in\mathbb R^d$ in class $k$ and $N_k=\sum_i r_{ik}>0$. The weighted mean and scatter are
\begin{equation}\label{eq:2}
\begin{aligned}
  \hat\mu_k &= \frac{1}{N_k}\sum_i r_{ik}x_i,\\
  S_k &= \sum_i r_{ik}(x_i-\hat\mu_k)(x_i-\hat\mu_k)^\top.
\end{aligned}
\end{equation}
The empirical covariance $S_k/N_k$ assigns zero variance to any direction orthogonal to all centered features with $r_{ik}>0$. To estimate variation along such directions, WCGT combines $S_k/N_k$ with $C_W$,
\begin{equation}\label{eq:3}
\hat\Sigma_k=(1-\beta_k)\frac{S_k}{N_k}+\beta_k C_W,
\qquad \beta_k=\frac{\nu}{N_k+\nu}.
\end{equation}
The transfer strength $\nu>0$ gives $C_W$ the weight of $\nu$ observations. A class with less support thus relies more on the shared covariance.

The contribution of $C_W$ varies across directions even at a fixed $\beta_k$ (Figure~\ref{fig:2}). Along directions where the initial examples vary, $C_W$ adjusts the empirical variance. For a unit vector $u$ orthogonal to their centered span, $C_W$ supplies the entire variance estimate, $\beta_k u^\top C_W u$. To evaluate this prediction, we need other examples from the same class.

We therefore calibrate $\nu$ by treating held-out base classes as novel. We estimate the shared covariance on the other classes and fit a Gaussian to a subset of each held-out class. We choose $\nu_W$ to minimize the negative log likelihood of the remaining examples (Appendix~\ref{sec:A.1}). We re-estimate $C_W$ on all base classes and initialize memory $\mathcal M_0$ by Eqs.~\eqref{eq:2}--\eqref{eq:3} with $\nu=\nu_W$ and memberships given by the labels. We then fix $C_W$ and $\nu_W$.

\subsection{Discovering and Remembering Novel Classes}\label{sec:3.2}

We estimate the probability that each $x_i\in U_t$ belongs to a novel class using a model fitted without $x_i$. We keep the old distributions fixed and fit $K_t$ provisional novel components $\mathcal T_f$ on four of five folds. For $x_i$ in the held-out fold $f$, equal class priors and adjusted Gaussian log densities $\tilde s_j$ (Appendix~\ref{sec:A.2}) give the novelty probability
\begin{equation}\label{eq:5}
m_i=\frac{\sum_{k\in\mathcal T_f}\exp\tilde s_k(x_i)}
{\sum_{j\in\mathcal H_{t-1}\cup\mathcal T_f}\exp\tilde s_j(x_i)}.
\end{equation}

\begin{algorithm}[!t]
\caption{Within-Class Geometry Transfer (WCGT)}
\label{alg:1}
\begin{algorithmic}[1]
\REQUIRE Labeled base data $S_0$, unlabeled batches $U_t$, and novel class counts $K_t$ for $t=1,\ldots,T$.
\STATE Adapt the encoder on $S_0$ and freeze it.
\STATE Calibrate $\nu_W$ on held-out base classes. Estimate $C_W$ and initialize $\mathcal M_0$ on all base classes.
\FOR{$t=1,\ldots,T$}
  \STATE Compute $m_i$ by out-of-fold screening (Eq.~\eqref{eq:5}).
  \STATE Fit $K_t$ groups to candidates with $m_i\geq0.5$, using $m_i$ as weights.
  \STATE Compute $q_{ik}$ and $r_{ik}=m_iq_{ik}$ for all $x_i\in U_t$.
  \STATE Estimate the novel class distributions in the original space by Eqs.~\eqref{eq:2}--\eqref{eq:3} and append them to $\mathcal M_{t-1}$ to obtain $\mathcal M_t$.
  \STATE Classify independent queries by Eq.~\eqref{eq:6}.
\ENDFOR
\ENSURE Predictions at each stage and final memory $\mathcal M_T$.
\end{algorithmic}
\end{algorithm}

Equation~\eqref{eq:5} sums over provisional components, so their labels need no alignment across folds. We pool all examples with $m_i\geq0.5$ as candidates for grouping. A direction with high variance within base classes may distinguish two novel classes. Whitening by $C_W$ would weaken this cue, so we initially scale all directions equally using $C_I=\tr(C_W)I_d/d$. We retain directions whose variance among candidates exceeds the estimated noise level. In this subspace, we fit a $K_t$-component Gaussian mixture with weights $m_i$ (Appendix~\ref{sec:A.3}).

Although only candidates determine the groups, we evaluate the fitted mixture on the entire batch to obtain $q_{ik}$, the probability of class $k$ given that $x_i$ is novel. Weighting each example by $r_{ik}=m_iq_{ik}$ limits the influence of likely old examples even when they strongly favor one novel class.

To store the new classes, we return to the original feature space and use the full $C_W$ with $\nu_W$ in Eqs.~\eqref{eq:2}--\eqref{eq:3}. We append $(\hat\mu_k,\hat\Sigma_k,N_k)$ for each novel class to $\mathcal M_{t-1}$ to form $\mathcal M_t$. The encoder and all earlier distributions remain fixed, so the score of a given query under each class is determined when that class first enters memory.

For an independent query $x$, we select the class with the highest log density among all classes seen so far, $\mathcal H_t=\mathcal H_{t-1}\cup\mathcal N_t$,
\begin{equation}\label{eq:6}
\begin{aligned}
\hat y(x)&=\arg\max_{j\in\mathcal H_t}s_j(x),\\
s_j(x)&=\log\mathcal N(x;\hat\mu_j,\hat\Sigma_j).
\end{aligned}
\end{equation}

\section{How Within-Class Geometry Transfer Improves Recognition}\label{sec:4}

If a novel instance and an old example lie at similar distances from a novel class center, can their directions from the center distinguish them? We fix the old class memory, membership weights, class mapping, and transfer strength. In Eq.~\eqref{eq:3}, we compare the within-class covariance $C_W$ with the total covariance $C_T$, rescaled to have the same trace as $C_W$. The resulting memories $W$ and $T$ have the same class centers and total variance for each class. They differ in how they allocate variance across directions.

\subsection{Variation in Unobserved Directions}\label{sec:4.1}

Even with soft memberships across the full batch, the initial observations can contribute very little variance along some directions. We first study the case of zero observed variance. Let the columns of $P$ form an orthonormal basis for a $p$-dimensional subspace of the null space of $S_k$, so $P^\top S_kP=0$. To compare relative variances, we normalize the trace to $p$ by setting $\mathcal S(A)=pA/\tr(A)$.

\begin{proposition}[Relative variance in unobserved directions]\label{prop:shape}
Let $\hat\Sigma_{j,k}$ be the covariance estimate for class $k$ in memory $j\in\{W,T\}$. For any positive transfer strength,
\begin{equation}\label{eq:7}
\mathcal S(P^\top\hat\Sigma_{j,k}P)
=\mathcal S(P^\top C_j P)\equiv G_j.
\end{equation}
\end{proposition}

Projecting Eq.~\eqref{eq:3} leaves only $\beta_k P^\top C_jP$, and normalization cancels $\beta_k$. The transfer strength rescales all variances in this subspace equally. Only the transferred covariance determines their relative magnitudes. Appendix~\ref{sec:B.1} bounds the approximation error when the contribution of observed scatter is small relative to the transferred term.

What should a shared covariance predict when classes vary in different ways? Let $U$ be the trace-normalized covariance of independent examples from the same class in this subspace. Given $P,C_W,C_T$, let $\bar U=\mathbb E[U\mid P,C_W,C_T]\succ0$. For any fixed positive definite prediction $G$, Figure~\ref{fig:1} measures the shape loss
\[
L(G,U)=\frac{\log\det G+\tr(G^{-1}U)}{p}.
\]
The expected excess loss relative to $\bar U$ is
\begin{equation}\label{eq:8}
\begin{aligned}
&\mathbb E[L(G,U)-L(\bar U,U)\mid P,C_W,C_T]\\
&\quad=\frac{\tr(G^{-1}\bar U)-\log\det(G^{-1}\bar U)-p}{p}\geq 0.
\end{aligned}
\end{equation}
Equality holds only for $G=\bar U$. The conditional mean $\bar U$ of the normalized covariance thus minimizes expected shape loss given the subspace and the two shared covariances. If centering within each class recovers this shape and differences between classes shift $G_T$ away from it, then $G_W$ has strictly lower expected loss. Empirically, $G_W$ achieves lower shape loss than $G_T$ for every one of the 120 novel classes in Figure~\ref{fig:1}.

\subsection{Ranking Novel and Old Examples}\label{sec:4.2}

How does predicting variation help recognition? A novel instance and an old example can deviate from the same novel class center in similar directions. Changing the covariance could then raise both scores. To see when the model can distinguish the two, we examine how the full covariance changes their relative ranking.

\begin{figure}[!t]
  \centering
  \includegraphics[width=0.97\columnwidth]{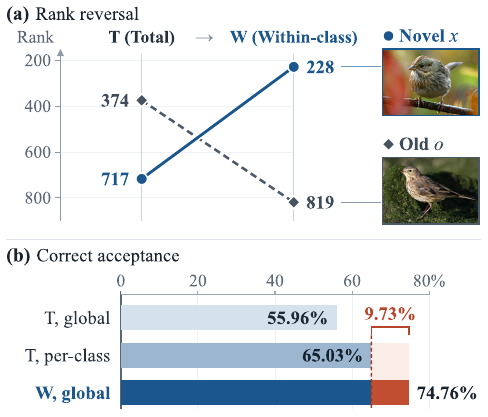}
  \caption{How within-class geometry changes the ranking. (a) A novel instance $x$ and an old example $o$ exchange ranks. (b) The red bracket marks the lower bound from Theorem~\ref{thm:rank} as a fraction of novel queries.}
  \label{fig:3}
\end{figure}

Let $H(x)$ be the best old-class score and $d_{j,k}(x)=s_{j,k}(x)-H(x)$ the margin for novel class $k$ in memory $j$. Write $A_k=\hat\Sigma_{W,k}$, $B_k=\hat\Sigma_{T,k}$, and $z=x-\hat\mu_k$. Equation~\eqref{eq:6} gives
\begin{equation}\label{eq:9}
\begin{aligned}
d_{W,k}(x)-d_{T,k}(x)
&=\underbrace{\frac12\log\frac{|B_k|}{|A_k|}}_{c_k}\\
&\quad+\underbrace{\frac12 z^\top(B_k^{-1}-A_k^{-1})z}_{\gamma_k(x)}.
\end{aligned}
\end{equation}
The constant $c_k$ is shared by all examples for class $k$, so only $\gamma_k(x)$ can change their order. Even at the same distance from the center, examples in different directions can receive different score increments. If both memories rank the true class first among novel classes, an increment exceeding its initial deficit to the best old class makes it the highest-scoring active class.

To quantify how many novel instances benefit from a change in ranking, we order queries by the margin $D_j(x)=\max_{k\in\mathcal N_t}d_{j,k}(x)$ between the best novel and old classes. For this analysis we accept a query as novel when its margin exceeds a threshold. Acceptance is correct if the selected novel class is also correct. A separate threshold for each candidate class can offset any class-specific constant, but it preserves the ordering within that class. This observation gives a lower bound. Ordinary recognition follows Eq.~\eqref{eq:6}.

\begin{table*}[t]
\centering
\caption[]{Recognition accuracy across stages on four benchmarks (\%).}\label{tab:1}
\begingroup
\setlength{\tabcolsep}{1.95pt}
\renewcommand{\arraystretch}{1.09}
\resizebox{\textwidth}{!}{%
\begin{tabular}{@{}llc*{5}{@{\hspace{6pt}}ccc}@{}}
\toprule
\multirow{2}{*}{Dataset} & \multirow{2}{*}{Method} & $S_0$ &
\multicolumn{3}{c}{$S_1$} & \multicolumn{3}{c}{$S_2$} & \multicolumn{3}{c}{$S_3$} & \multicolumn{3}{c}{$S_4$} & \multicolumn{3}{c}{$S_5$} \\
\cmidrule(lr){3-3}\cmidrule(lr){4-6}\cmidrule(lr){7-9}\cmidrule(lr){10-12}\cmidrule(lr){13-15}\cmidrule(lr){16-18}
& & All & All & Old & New & All & Old & New & All & Old & New & All & Old & New & All & Old & New \\
\midrule
\multirow{6}{*}{C100} & PromptCCD & 85.20 & 63.71 & 65.03 & 57.13 & 61.80 & 62.86 & 55.46 & 60.14 & 61.81 & 53.54 & 52.65 & 52.89 & 50.72 & 55.53 & 55.64 & 54.54 \\
 & Happy & 90.10 & \underline{83.62} & 85.08 & 76.30 & 75.83 & 80.85 & 45.70 & 70.03 & 73.50 & 45.70 & 64.70 & 65.06 & 61.80 & 60.77 & 62.02 & 49.50 \\
 & GOAL & 91.00 & 82.80 & 86.40 & 65.10 & 77.80 & 84.00 & 62.40 & 71.80 & 82.80 & 53.50 & 66.60 & 83.80 & 45.10 & 61.50 & 79.20 & 43.80 \\
 & VC-CGCD & 90.64 & 83.22 & 83.56 & 81.50 & 76.33 & 85.26 & 54.00 & 70.55 & 79.74 & 55.23 & 64.99 & 81.94 & 43.80 & 61.28 & 62.70 & 48.50 \\
 & VB-CGCD$^{\dagger}$ & 92.10 & \textbf{88.25} & 89.82 & 80.40 & \underline{86.14} & 86.68 & 82.90 & \underline{84.20} & 84.67 & 80.90 & \underline{83.08} & 83.51 & 79.60 & \underline{81.49} & 82.61 & 71.40 \\
\cmidrule{2-18}
 & \textbf{WCGT} & 92.72 & \textbf{88.25} & 90.82 & 75.40 & \textbf{87.19} & 87.25 & 86.83 & \textbf{85.93} & 85.93 & 85.90 & \textbf{85.73} & 85.25 & 89.57 & \textbf{84.22} & 84.86 & 78.50 \\
\midrule
\multirow{6}{*}{Tiny} & PromptCCD & 79.23 & 64.10 & 64.72 & 61.02 & 61.43 & 62.07 & 57.58 & 56.39 & 57.08 & 51.53 & 55.38 & 55.52 & 54.27 & 50.74 & 50.82 & 50.00 \\
 & Happy & 85.76 & 77.80 & 82.68 & 53.40 & 72.26 & 76.02 & 49.70 & 65.29 & 70.06 & 31.90 & 57.79 & 61.40 & 28.90 & 54.93 & 56.08 & 44.60 \\
 & GOAL & 86.10 & 77.10 & 81.90 & 52.80 & 72.10 & 80.30 & 51.60 & 67.30 & 77.00 & 51.10 & 61.50 & 76.40 & 42.80 & 57.20 & 74.50 & 39.90 \\
 & VC-CGCD & 85.15 & 77.15 & 80.88 & 58.50 & 70.54 & 81.38 & 43.45 & 63.52 & 78.88 & 37.93 & 57.56 & 77.68 & 32.40 & 53.25 & 75.98 & 30.52 \\
 & VB-CGCD$^{\dagger}$ & 88.56 & \underline{84.90} & 86.34 & 77.70 & \underline{81.99} & 83.95 & 70.20 & \underline{79.66} & 81.06 & 69.90 & \underline{76.66} & 78.61 & 61.00 & \underline{74.29} & 75.99 & 59.00 \\
\cmidrule{2-18}
 & \textbf{WCGT} & 88.94 & \textbf{87.21} & 87.81 & 84.17 & \textbf{84.75} & 86.34 & 75.23 & \textbf{82.68} & 83.90 & 74.07 & \textbf{79.93} & 81.83 & 64.73 & \textbf{78.25} & 79.25 & 69.27 \\
\midrule
\multirow{6}{*}{IN100} & PromptCCD & 91.18 & 82.11 & 82.36 & 80.84 & 80.03 & 80.36 & 78.02 & 77.78 & 78.03 & 76.05 & 67.37 & 67.54 & 65.99 & 63.97 & 64.08 & 62.95 \\
 & Happy & 96.20 & 91.20 & 95.36 & 70.40 & 87.83 & 90.83 & 69.80 & 85.22 & 86.40 & 77.00 & 81.93 & 83.00 & 73.40 & 78.58 & 79.11 & 73.80 \\
 & GOAL & 96.20 & \textbf{93.90} & 95.90 & 83.80 & 88.80 & 94.90 & 73.70 & 86.40 & 94.40 & 72.90 & 81.20 & 92.40 & 68.40 & 79.30 & 93.00 & 66.60 \\
 & VC-CGCD & 96.21 & 91.10 & 95.52 & 69.00 & 86.31 & 94.72 & 65.30 & 83.33 & 93.96 & 65.60 & 78.60 & 92.24 & 61.55 & 76.72 & 91.88 & 61.55 \\
 & VB-CGCD$^{\dagger}$ & 94.12 & \underline{93.10} & 93.04 & 93.40 & \underline{90.86} & 91.90 & 84.60 & \underline{88.53} & 89.49 & 81.80 & \underline{86.00} & 87.38 & 75.00 & \underline{85.00} & 85.09 & 84.20 \\
\cmidrule{2-18}
 & \textbf{WCGT} & 94.32 & 93.03 & 93.04 & 93.00 & \textbf{91.74} & 92.20 & 89.00 & \textbf{90.38} & 91.20 & 84.60 & \textbf{88.09} & 89.08 & 80.13 & \textbf{87.40} & 87.34 & 87.93 \\
\midrule
\multirow{6}{*}{CUB} & PromptCCD & 82.10 & 63.21 & 63.91 & 59.71 & 51.00 & 52.17 & 43.98 & 51.80 & 52.57 & 41.43 & 46.21 & 46.86 & 41.61 & 50.95 & 51.16 & 49.06 \\
 & Happy & 86.00 & 77.83 & 82.44 & 55.37 & 68.19 & 76.24 & 21.51 & 63.44 & 67.47 & 34.63 & 58.39 & 61.90 & 31.14 & 54.37 & 56.70 & 33.67 \\
 & GOAL & 90.40 & \underline{81.10} & 83.10 & 71.30 & 73.10 & 76.40 & 65.00 & 69.00 & 76.10 & 57.30 & 64.20 & 74.60 & 51.40 & 61.90 & 76.00 & 47.90 \\
 & VC-CGCD & 90.11 & 79.99 & 87.34 & 44.37 & 72.15 & 83.91 & 43.05 & 67.31 & 82.77 & 41.70 & 62.94 & 79.99 & 41.79 & 58.75 & 78.29 & 39.38 \\
 & VB-CGCD$^{\dagger}$ & 86.41 & 78.35 & 83.99 & 49.30 & \underline{73.31} & 76.98 & 51.45 & \underline{70.77} & 71.60 & 64.86 & \underline{66.85} & 69.95 & 41.37 & \underline{64.76} & 65.98 & 53.51 \\
\cmidrule{2-18}
 & \textbf{WCGT} & 87.78 & \textbf{82.72} & 84.63 & 72.89 & \textbf{79.79} & 80.62 & 74.84 & \textbf{78.57} & 78.31 & 80.48 & \textbf{76.40} & 77.52 & 67.19 & \textbf{75.12} & 75.34 & 73.16 \\
\bottomrule
\end{tabular}}
\endgroup
\par\smallskip
\begin{minipage}{\linewidth}
\footnotesize \textbf{Bold} and \underline{underlining} mark the best and second-best distinct All scores at $S_1$--$S_5$. $^{\dagger}$\,Our single-run reproduction of VB-CGCD.
\end{minipage}
\end{table*}

\begin{theorem}[Number of novel instances with improved ranking]\label{thm:rank}
Allow each memory to accept at most $b$ old examples as novel. Among novel queries, count only those for which $T$ selects the correct class among novel classes. Suppose $W$ correctly accepts $M$ of these queries with one global threshold. Let $F(b)$ be the largest number that $T$ can correctly accept by optimizing a threshold for each class while keeping its best novel class for every query fixed. Treat tied scores within a candidate class together.

Then at least
\[
\boxed{\max\{M-F(b),0\}}
\]
distinct novel instances $x$ each have an old counterpart $o$ rejected by $W$ with the following properties. Under $T$, both select the true class $k$ of $x$ as their best novel class, and $o$ ranks ahead of or ties with $x$. Under $W$, $x$ is correctly accepted, ranks strictly ahead of $o$, and satisfies
\begin{equation}\label{eq:10}
\gamma_k(x)-\gamma_k(o)>d_{T,k}(o)-d_{T,k}(x)\geq 0.
\end{equation}
\end{theorem}

\begin{proof}
Group queries by their best novel class under $T$. For each group, set its threshold to the largest $D_T$ among old examples rejected by $W$ in that group. If there are none, accept the whole group. Every old example accepted by this rule is also accepted by $W$, so the rule respects the same budget. At most $F(b)$ of the $M$ instances pass these thresholds. Each remaining instance $x$ ranks below or ties with an old example $o$ in its group that $W$ rejects. Since $W$ correctly accepts $x$, we have
\[
d_{W,k}(x)=D_W(x)>D_W(o)\geq d_{W,k}(o).
\]
Applying Eq.~\eqref{eq:9} to the pair cancels $c_k$ and gives Eq.~\eqref{eq:10}. Appendix~\ref{sec:C} gives the full argument.
\end{proof}

In Figure~\ref{fig:3}(a), any threshold under $T$ that accepts $x$ also accepts $o$. The quadratic term in Eq.~\eqref{eq:9} reverses their order under $W$. Panel (b) counts novel queries for which $T$ selects the correct novel candidate. Under the same budget, $W$ correctly accepts $M$ of these queries, whereas $T$ can accept at most $F(b)$ with class-specific thresholds. The bracket marks the resulting lower bound as a fraction of all novel queries.

% Keep short parts of split paragraphs together in both columns.
\begingroup
\clubpenalty=10000 \widowpenalty=10000
\section{Experiments}\label{sec:5}

\subsection{Experimental Protocol}\label{sec:5.1}

We evaluate WCGT on CIFAR-100 (C100)~\citep{r19}, TinyImageNet (Tiny)~\citep{r20}, ImageNet-100 (IN100)~\citep{r21,r22}, and CUB-200-2011 (CUB)~\citep{r18}. Following Happy~\citep{r1} and VB-CGCD~\citep{r2}, we use half of the classes as labeled base classes and introduce the rest over five stages. Each unlabeled batch mixes old and novel classes. The number of arriving classes is known, with 10 per stage on C100 and IN100 and 20 on Tiny and CUB.

After base training, we freeze the DINO ViT-B/16 encoder~\citep{r12} and extract 768-dimensional features. Appendix~\ref{sec:A.5} describes adaptation with BOFT~\citep{r13}. At discovery, the evaluator uses the Hungarian algorithm~\citep{r17} to match predicted groups to the true classes of support examples and retains this mapping in later stages. The model has no access to the mapping or to query labels. On an independent query set, we measure accuracy on all classes seen so far (All), classes seen before the current stage (Old), and classes introduced at this stage (New). We report the average results over three runs with different random seeds.

\subsection{Main Results}\label{sec:5.2}

As methods differ in how they define old and novel classes, we use overall accuracy to compare all methods. WCGT achieves the highest overall accuracy on every dataset from the second stage onward (\mbox{Table~\ref{tab:1}}). Its lead over VB-CGCD grows at every stage on each dataset, from an average of 1.65 percentage points at the first stage to 4.86 at the fifth.

WCGT and VB-CGCD use the same old and novel class splits, allowing a closer comparison. On C100 and IN100, their overall accuracies are nearly identical at the first stage, and WCGT initially trails VB-CGCD on novel classes. Over the next four stages, WCGT outperforms it on both old and novel classes. On Tiny and CUB, this advantage is already present at the first stage. On CUB in particular, the two methods differ by only 0.64 percentage points on old classes, yet WCGT leads by 23.59 points on novel classes.

Each cohort of novel classes counts toward Old at the next stage. How much of the final gap was already present when each cohort first appeared? We weight the accuracy gap at each cohort's first evaluation by its share of the final query set. Averaged over datasets, the base classes account for only 0.32 percentage points, while the five novel cohorts contribute 4.33 points in total. Their sum is close to the observed final gap of 4.86 points, suggesting that much of the final advantage arose from recognizing novel classes more accurately at discovery.

\subsection{Ablation Studies}\label{sec:5.3}

WCGT uses the within-class covariance $W$ to estimate novel class distributions. Should it also use $W$ to decide which examples belong to the same novel class?

Scaling features by $W$ reduces the contribution of directions with high within-class variance to distances between examples. If these variations also occur within novel classes, the model is less likely to split a class. But if two novel classes differ along those directions, it may merge them.

\begin{table}[!t]
\caption{Final overall accuracy (\%) by grouping strategy.}
\label{tab:2}
\centering
\small
\renewcommand{\arraystretch}{1.46}
\setlength{\tabcolsep}{3.7pt}
\begin{tabular*}{\columnwidth}{@{\extracolsep{\fill}}lccccc@{}}
\toprule
Group & C100 & Tiny & IN100 & CUB & Mean\\
\midrule
$W$ & 82.94 & 77.39 & 85.89 & \textbf{76.81} & 80.76\\
$I$ (WCGT) & \textbf{84.22} & \textbf{78.25} & \textbf{87.40} & 75.12 & \textbf{81.25}\\
\bottomrule
\end{tabular*}
\end{table}

To retain cues that could distinguish novel classes, WCGT uses an isotropic covariance $I$ for grouping. This choice retains only the mean within-class variance of the base classes and initially scales every direction equally. The distribution of the current candidates then determines the directions used for grouping.

Using $I$ improves overall accuracy on three datasets (\mbox{Table~\ref{tab:2}}). On these datasets, images of the same class are less likely to fall into different groups, and images assigned to the same group are more likely to belong to the same class. CUB is the exception, with fewer errors of both kinds under $W$ (\mbox{Appendix~\ref{sec:D.3}}).

\begin{table}[!t]
\caption{Shared covariance and transfer weighting (\%).}
\label{tab:3}
\centering
\small
\renewcommand{\arraystretch}{1.46}
\begin{tabular*}{\columnwidth}{@{\extracolsep{\fill}}clccc@{}}
\toprule
Cov. & Weight & New & Old & All\\
\midrule
$I$ & Adaptive & 51.80 & 88.06 & 82.86\\
$T$ & Adaptive & 53.87 & \textbf{88.13} & 83.20\\
$W$ & Fixed & 78.48 & 85.12 & 84.13\\
$W$ & Adaptive & \textbf{78.60} & 86.94 & \textbf{85.73}\\
\bottomrule
\end{tabular*}
\end{table}

Once the groups are formed, the model must estimate how members of each class might vary. Consider the terns in \mbox{Figure~\ref{fig:1}}. If the initial examples show only perched birds, the model may underestimate how much pose can change their features. A bird of the same species in flight could then score higher under an old class than under its own.

By Proposition~\ref{prop:shape}, transfer strength only rescales the variances along unobserved directions. The choice of covariance sets their relative magnitudes. An isotropic covariance $I$ assigns the same variance to every such direction, while a total covariance $T$ can interpret differences in plumage between species as variation within one species. When storing a new class, WCGT therefore uses $W$ to estimate relative variation from differences within each base class.

We hold the groups formed with $W$ fixed and calibrate the transfer strength separately for each reference. In \mbox{Table~\ref{tab:3}}, $W$ outperforms $I$ and $T$ on both New and All. With $I$ or $T$, about four in ten novel examples are assigned to old classes. With $W$, this fraction falls to 11.54\% (\mbox{Appendix~\ref{sec:D.4}}).

\begin{figure}[!t]
  \centering
  \includegraphics[width=\columnwidth]{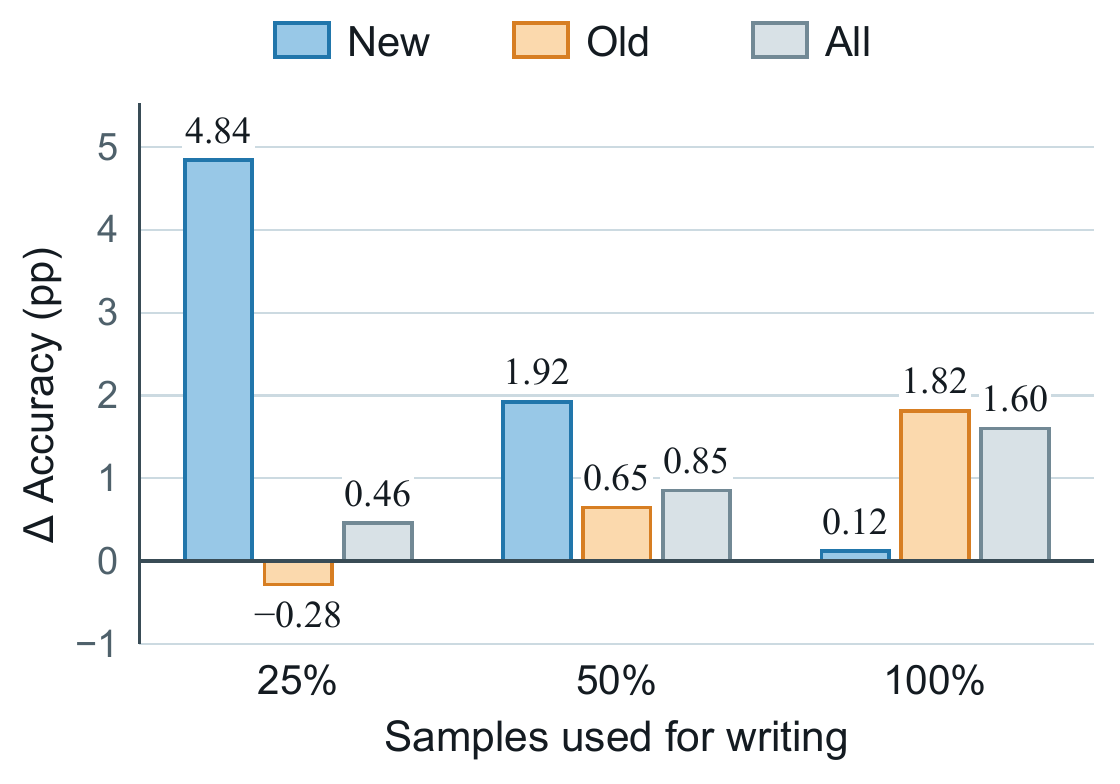}
  \caption{Accuracy changes with adaptive versus fixed weighting.}
  \label{fig:4}
\end{figure}

\begin{figure*}[t]
  \centering
  \includegraphics[width=\textwidth]{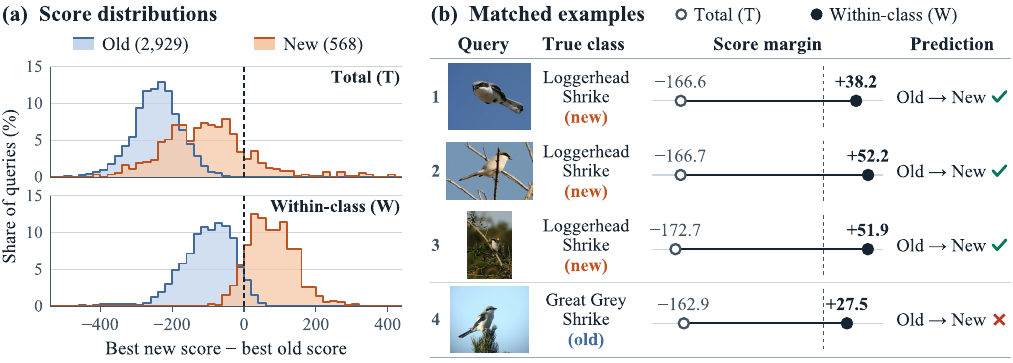}
  \caption{Margins between the best novel and old classes and the resulting predictions under the two covariance estimates.}
  \label{fig:5}
\end{figure*}

With $W$, adaptive and fixed weighting differ by only 0.12 percentage points in novel-class accuracy. Does this small gap persist when fewer examples are available to estimate the class distribution?

Fixed weighting assigns the shared covariance the same weight for every novel class. Yet the fewer examples a class has, the harder it is to estimate how its members vary. In Eq.~\eqref{eq:3}, the base covariance contributes the equivalent of $\nu$ observations. A smaller total membership $N_k$ thus gives $W$ more weight. Classes with stronger support rely more on their own observations.

When half or a quarter of the examples contribute to the memory estimate, the novel-class gain from adaptive weighting grows to 1.92 and 4.84 percentage points, respectively (\mbox{Figure~\ref{fig:4}}). With all examples available, the gain comes mainly from old classes, whose accuracy increases by 1.82 points.

\subsection{Analysis}\label{sec:5.4}

How does the choice of covariance affect recognition? We compare $T$ and $W$ at the same transfer strength $\nu_W$. In \mbox{Figure~\ref{fig:5}(a)}, replacing $T$ with $W$ corrects 353 novel examples previously assigned to old classes. For 338 of them, both estimates already ranked the true class first among novel classes. The decision hinged on its score relative to the best old class.

For all four images in \mbox{Figure~\ref{fig:5}(b)}, the model selects the Loggerhead Shrike as the best novel class. Only the first three belong to this species. Under $T$, the fourth image, a Great Grey Shrike from an old class, has the largest margin. Any uniform score increase that admits one of the first three also admits the fourth.

Under $W$, the model correctly recognizes the first three images and misclassifies the fourth as novel. Its margin, however, drops from first to last. A single threshold can now separate these four images. The class-specific constant in Eq.~\eqref{eq:9} leaves their order unchanged. The quadratic term raises the first three margins more than the fourth.

Proposition~\ref{prop:shape} identifies the transferred covariance as the source of relative variance estimates along unobserved directions. In \mbox{Figure~\ref{fig:1}}, $W$ estimates these relative variances more accurately for all 120 novel classes. Once a class enters memory, can the model predict the directions in which other members will deviate from its center? After factoring out distance, $W$ gives a higher mean directional log density for 291 of the 300 novel classes (\mbox{Table~\ref{tab:4}}, \mbox{Appendix~\ref{sec:B.3}}).

\begin{table}[!t]
\caption{Directional prediction and pairwise ranking.}
\label{tab:4}
\centering
\small
\renewcommand{\arraystretch}{1.14}
\setlength{\tabcolsep}{1.5pt}
\begin{tabular*}{\columnwidth}{@{\extracolsep{\fill}}lccccc@{}}
\toprule
& Directional & \multicolumn{2}{c}{Pair acc. (\%)} & \multicolumn{2}{c}{Improved rank (\%)}\\
\cmidrule(lr){3-4}\cmidrule(lr){5-6}
Dataset & gains & $T$ & $W$ & Lower bound & Observed\\
\midrule
C100  & 49/50 & 96.79 & 97.85 & 1.31 & 15.24\\
Tiny  & 100/100 & 96.87 & 97.03 & 0.00 & 5.39\\
IN100 & 50/50 & 99.09 & 99.20 & 0.00 & 2.51\\
CUB   & 92/100 & 85.54 & 96.74 & 9.73 & 25.31\\
\bottomrule
\end{tabular*}
\end{table}

Better directional prediction may raise the scores of both novel and old examples when they deviate from a class center in similar directions. By Eq.~\eqref{eq:10}, the extra gain for the novel example must exceed the original gap for their order to reverse. We pair novel and old examples that select the same candidate novel class under both estimates (\mbox{Appendix~\ref{sec:C.4}}). The pair is ranked correctly if the example belonging to that class has the larger margin.

On Tiny and IN100, directional predictions improve for every novel class, but $T$ already ranks nearly all pairs correctly (\mbox{Table~\ref{tab:4}}). CUB has more initial ranking errors. Switching to $W$ increases pairwise ranking accuracy by 11.20 percentage points.

At a 5\% limit on false acceptance of old examples, $W$ improves correct acceptance of novel queries by 7.70 percentage points over $T$ on average. Queries for which both estimates select the correct novel class account for 6.00 points of this gain, consistent with \mbox{Figure~\ref{fig:5}(a)}.

Could $T$ reproduce the decisions of $W$ simply by changing class thresholds? Consider a novel instance correctly accepted by $W$ for which $T$ also selects the correct novel class. Accepting it under $T$ would necessarily admit all old examples ranked above or tied with it for the same candidate class. If $W$ rejects even one of these examples, the change in ordering has allowed the model to separate the pair. On CUB, 25.31\% of all novel instances satisfy this criterion, compared with the lower bound of 9.73\% from Theorem~\ref{thm:rank} (\mbox{Table~\ref{tab:4}}).

Once WCGT stores a class, its distribution stays fixed. A given image keeps the same score under that class, but a newly added class may score higher. To examine this competition, we track the same cohorts of novel classes over subsequent stages.

\begin{figure}[!t]
  \centering
  \includegraphics[width=\columnwidth]{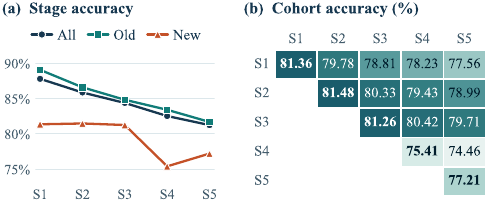}
  \caption{Accuracy by stage and by cohort of novel classes.}
  \label{fig:6}
\end{figure}

The New curve in \mbox{Figure~\ref{fig:6}(a)} follows the diagonal in \mbox{Figure~\ref{fig:6}(b)}. Consecutive points describe different cohorts at discovery. The curve drops by 5.85 percentage points from stage three to stage four. Tracking the same cohort along the third row of \mbox{Figure~\ref{fig:6}(b)} reveals a decline of only 0.84 points over that interval.

Whenever a previously recognized member of a novel cohort was misclassified at the next stage, the predicted class was one that had just arrived (\mbox{Appendix~\ref{sec:D.9}}). Even with fixed class distributions, the model faces a growing set of competitors. How well the initial memory captures within-class variation therefore matters both for recognizing a class at discovery and for distinguishing its members from classes that have yet to appear.
\par\endgroup

\section{Conclusion}\label{sec:6}

When a novel class first enters memory, WCGT combines its observed variation with patterns learned within base classes. The transferred covariance determines relative variances along unobserved directions. This can help distinguish a novel instance from an old example at a similar distance from the class center. Across four benchmarks, WCGT improves mean accuracy on newly discovered classes at all five stages. For the first four cohorts, its average lead over the variants using $W$ or $I$ throughout persists through the final stage.

\AddToHookNext{shipout/after}{\balance}
\renewcommand{\bibsection}{%
  \section*{\refname}%
  \addcontentsline{toc}{section}{\refname}}
\bibliographystyle{unsrtnat}
\bibliography{refs}

\onecolumn
\nobalance
\appendix
\appendixlayout
\counterwithin{table}{section}
\counterwithin{figure}{section}
\numberwithin{equation}{section}
\renewcommand{\thetable}{\Alph{section}\arabic{table}}
\renewcommand{\thefigure}{\Alph{section}\arabic{figure}}
\renewcommand{\theHequation}{app.\Alph{section}.\arabic{equation}}
\renewcommand{\theHtable}{app.\Alph{section}.\arabic{table}}
\renewcommand{\theHfigure}{app.\Alph{section}.\arabic{figure}}
\section{Implementation and evaluation}\label{sec:A}

\subsection{Estimation and transfer calibration}\label{sec:A.1}

For a Gaussian distribution with mean $\mu$ and covariance $\Sigma$, let $s(x;\mu,\Sigma)$ be its log density at $x$. To estimate class $k$, we penalize departures from a positive definite reference $C$ through the objective
\begin{equation}\label{eq:obj}
\min_{\mu\in\mathbb R^d,\,\Sigma\succ0}
\left\{-\sum_i r_{ik}s(x_i;\mu,\Sigma)+
\nu D_{\mathrm{KL}}\!\left(\mathcal N(0,C)\,\Vert\,\mathcal N(0,\Sigma)\right)\right\}.
\end{equation}
In WCGT, $C=C_W$. Replacing $C$ by the corresponding shared covariance gives the other estimators considered in the paper.

\begin{lemma}[Estimation with fixed memberships]\label{lem:fixed}
For fixed nonnegative $r_{ik}$ with $N_k>0$, $C\succ0$ and $\nu>0$, the objective in Eq.~\eqref{eq:obj} has a unique minimizer given by Eqs.~\eqref{eq:2}--\eqref{eq:3}.

\end{lemma}
\begin{proof} For each $\Sigma\succ0$, the weighted quadratic term has a unique minimum at $\mu=\hat\mu_k$. Set $P=\Sigma^{-1}$. Up to constants, Eq.~\eqref{eq:obj} then reduces to $\tfrac12\operatorname{tr}[(S_k+\nu C)P]-\tfrac12(N_k+\nu)\log\det P$. This function is strictly convex on the positive definite cone. Its gradient vanishes when $(N_k+\nu)P^{-1}=S_k+\nu C$, which yields Eq.~\eqref{eq:3}. Since $S_k+\nu C\succ0$, the solution remains positive definite even for rank-deficient scatter.
\end{proof}

The penalty compares zero-mean Gaussians, so it leaves the center free to follow current members. Along any unit direction $u$, Eq.~\eqref{eq:3} moves the empirical variance $u^\top S_k u/N_k$ a fraction $\beta_k$ of the way toward $u^\top C u$. The fraction of the estimated variance supplied by the reference is
\[
\frac{\nu u^\top C u}{u^\top S_k u+\nu u^\top C u}.
\]
This fraction can vary by direction even for a single $\beta_k$. In the illustrative example in Figure~\ref{fig:2}, $\nu=3$ gives reference weights of 75\%, 50\%, and 25\% for $N_k=1,3,9$, respectively. At $N_k=3$, the observed variance 0.83 and reference variance 0.63 average to 0.73. In the unobserved direction, half of the reference variance 0.80 gives 0.40.

For base features $X$ and labels $Y$, the law of total covariance gives
\[
\Cov(X)=\mathbb E[\Cov(X\mid Y)]+\Cov(\mathbb E[X\mid Y]).
\]
To estimate the first term, we pool the residuals from each class mean with equal weight per image. Given their second moment $M$, Ledoit--Wolf shrinkage~\citep{r11} with mean fixed at zero gives $C_W=(1-\lambda)M+\lambda\tr(M)I_d/d$. Here $\lambda$ controls shrinkage of $M$, while $\beta_k$ controls transfer to class $k$. For the shuffled-label control, we permute labels, preserving group sizes $n_c$. For $n_c>1$ we recompute the group mean $\bar x_c$ and use $\sqrt{n_c/(n_c-1)}(x_i-\bar x_c)$ to account for the fitted mean.

We randomly divide base classes into two folds, estimate $C$ on one and treat the other as novel, then swap folds. Within each held-out class, odd and even positions in a random permutation form support $A$ and validation set $V$. We swap $A$ and $V$ so each example serves once for validation.

Fitting Eqs.~\eqref{eq:2}--\eqref{eq:3} to $A$ gives $\hat\mu_A$ and $\hat\Sigma_A(C,\nu)$. We minimize the mean negative log likelihood per dimension over all splits $(A,V,C)$,
\begin{equation}\label{eq:4}
\mathcal L(\nu)=
-\frac{\displaystyle\sum_{(A,V,C)}\sum_{x\in V}
  \log\mathcal N\big(x;\hat\mu_A,\hat\Sigma_A(C,\nu)\big)}
{\displaystyle d\sum_{(A,V,C)}|V|}.
\end{equation}

After whitening by $C^{-1/2}$, let $s_j$ be the singular values of the centered support matrix with examples as rows. The whitened covariance has eigenvalues $(s_j^2+\nu)/(|A|+\nu)$ along its right singular vectors and $\nu/(|A|+\nu)$ on the orthogonal complement. For validation features centered at the support mean, we precompute squared projections onto these vectors and the squared residual norms. These determine all terms in Eq.~\eqref{eq:4} that depend on $\nu$, since the whitening Jacobian is constant.

\begin{table}[!t]
\centering
\caption{Calibrated transfer strengths and retained grouping dimensions.}\label{tab:A1}

\begingroup
\setlength{\tabcolsep}{5pt}
\renewcommand{\arraystretch}{1.14}
\small
\begin{tabular}{@{}lcccc@{}}\toprule
\textbf{Dataset} & \textbf{$\nu_W$} & \textbf{$\nu_I$} & \textbf{$\nu_T$} & \textbf{Dimension $r$} \\\midrule
CIFAR-100 & 434.841 & 118.880 & 1003.020 & 228--238 \\
CUB-200-2011 & 363.716 & 101.120 & 776.555 & 93--103 \\
TinyImageNet & 586.568 & 158.268 & 1128.943 & 269--273 \\
ImageNet-100 & 600.499 & 155.508 & 1283.272 & 276--285 \\
\bottomrule\end{tabular}

\endgroup
\end{table}

We test 49 log-spaced strengths in $[10^{-2},10^6]$ and refine $\log\nu$ between the two neighbors of the best grid point, using the adjacent interval at either endpoint. We calibrate $C_I=\sigma_0^2 I_d$ with $\sigma_0^2=\tr(C_W)/d$ and $C_T$ separately in the same way. For $C_T$, we shrink the globally centered base covariance and rescale it to match $\tr(C_W)$ in that fold. Table~\ref{tab:A1} reports the strengths and the range of grouping dimensions over 15 fits per dataset (five stages and three runs).

\subsection{Provisional components and out-of-fold screening}\label{sec:A.2}

For each of five folds $f$ of $U_t$, we fit $K_t$ provisional novel components $\mathcal T_f$ on the other four folds, holding old distributions fixed. We score only the held-out fold with this fit.

For each of the $n_0$ base images, we take the maximum unadjusted Gaussian log density over the $K_0$ base classes. The fifth percentile $\tau_0$ of these maxima serves only for initialization. During screening we adjust each historical and provisional covariance according to

\begin{equation*}
\begin{aligned}
b(N)&=\frac{n_0-K_0}{n_0-K_0-d}
\left(1+\frac{1}{\max(N,1)}\right),\\
\tilde s_j(x)&=s(x;\mu_j,b(N_j)\Sigma_j).
\end{aligned}
\end{equation*}

All datasets satisfy $n_0-K_0>d$. We use the stored $N_j$ for historical classes and sum current responsibilities over the four training folds for provisional components. The variance inflation increases as support falls, reaching its maximum at $N_j\leq1$.

Among training images we select those whose maximum unadjusted historical score falls below $\tau_0$, taking the $K_t$ lowest maxima if too few qualify. With $\bar x_0$ the base mean, we initialize the provisional components by running $K$-means with three restarts on $C_W^{-1/2}(x_i-\bar x_0)$ for the selected images. We assign each remaining training image to the historical class maximizing $\tilde s_h(x_i)$.

Let $p_{ij}$ be the responsibility of component $j$ for training image $i$, with $j$ ranging over both historical and provisional components. At each iteration we set the mixture proportions to $\pi_j\propto\sum_i p_{ij}$. For the provisional components only, we update the Gaussian parameters in the original space using Eqs.~\eqref{eq:2}--\eqref{eq:3} with weights $p_{ij}$, reference $C_W$, and strength $\nu_W$. We then update the responsibilities for all components.

\begin{equation*}
p_{ij}^{\mathrm{next}}=\frac{\pi_j\exp\tilde s_j(x_i)}
{\sum_\ell\pi_\ell\exp\tilde s_\ell(x_i)}.
\end{equation*}

For held-out images, Eq.~\eqref{eq:5} gives every class equal prior weight. For equal densities this gives $m_i=K_t/(|\mathcal H_{t-1}|+K_t)$. We evaluate the sums in the log domain and clip $m_i$ to $[0,1]$.

Summing over provisional components makes $m_i$ independent of their ordering across folds. The resulting novelty probabilities weight the grouping step.

\subsection{Spectral selection and weighted grouping}\label{sec:A.3}

For grouping, we center each feature at the base mean and rescale it by the common standard deviation, $z_i=(x_i-\bar x_0)/\sigma_0$. Suppose the candidate pool $\mathcal P_t=\{i:m_i\geq0.5\}$ contains $n$ images. We compute the unweighted mean $\bar z$ of their $z_i$ and the sample covariance with denominator $n-1$. Write $(\lambda_j,u_j)$ for its eigenpairs in descending order of $\lambda_j$. Let $\gamma=d/n$, and let $m_+(\gamma)$ be the median of the Marchenko--Pastur distribution~\citep{r15} conditional on a positive eigenvalue. We estimate the background variance $\hat b$ and retain the directions indexed by $\mathcal J$.

\begin{equation*}
\begin{aligned}
\hat b&=\frac{\operatorname{median}\{\lambda_j:1\le j\le\min(n-1,d)\}}{m_+(\gamma)},\\
\mathcal J&=\{j:\lambda_j>\hat b(1+\sqrt{\gamma})^2\}.
\end{aligned}
\end{equation*}

For $\gamma>1$, we use $m_+(\gamma)=\gamma m_+(1/\gamma)$ to exclude structural zeros from the population median, consistent with the empirical median above. Motivated by eigenvector alignment in spiked covariance models~\citep{r23}, we assign each $j\in\mathcal J$ a scale $w_j$.

\begin{equation*}
\begin{aligned}
a_j&=\lambda_j/\hat b-1-\gamma,\\
\theta_j&=\frac{a_j+\sqrt{\max(0,a_j^2-4\gamma)}}{2},\\
w_j&=\sqrt{\frac{\max(0,1-\gamma/\theta_j^2)}{1+\gamma/\theta_j}}.
\end{aligned}
\end{equation*}

Let $U$ collect the retained directions as columns, $D=\operatorname{diag}(w_j)$, and $r=|\mathcal J|$. The grouping coordinates are $v_i=DU^\top(z_i-\bar z)$. We use the spectral edge to select the dimension from the current candidate pool, which can contain both old and novel images. The resulting $r$ can differ from $K_t-1$.

Within the pool, we run weighted $K$-means with weights $m_i$ and 20 restarts. The best partition initializes the conditional assignments for a $K_t$-component Gaussian mixture. We fit it by expectation maximization~\citep{r16}, alternating between parameter and assignment updates. In the $v_i$ coordinates we apply Eqs.~\eqref{eq:2}--\eqref{eq:3} with weights $m_iq_{ik}$, reference $D^2$, and strength $\nu_Wr/d$. Denote the resulting parameters by $\mu_k^g,\Sigma_k^g$. Normalizing the groups' total weights over the pool gives the mixture proportions $\omega_k$. We update

\begin{equation*}
q_{ik}=\frac{\omega_k\exp s(v_i;\mu_k^g,\Sigma_k^g)}
{\sum_\ell\omega_\ell\exp s(v_i;\mu_\ell^g,\Sigma_\ell^g)}.
\end{equation*}

Here $s$ is the $r$-dimensional Gaussian log density. We use this expression to compute the final $q_{ik}$ for the entire batch $U_t$. The grouping coordinates use the mean variance of $C_W$, and the strength in the reduced space derives from $\nu_W$.

Rescaling and selecting directions have different effects. Fix the retained subspace and initial responsibilities and suppose $D$ is invertible. Under the coordinate change by $D$ and the corresponding change of reference from $I_r$ to $D^2$, each mean and covariance become $D\mu$ and $D\Sigma D^\top$. All log densities shift by $-\log|\det D|$, leaving normalized responsibilities unchanged. Rescaling can still affect initialization through the distances used by $K$-means. Truncation changes the subspace in which grouping takes place.

\subsection{Stopping rules, numerical details, and cost}\label{sec:A.4}

We run both mixtures for at most 24 iterations, stopping when the largest absolute change in responsibilities falls below $10^{-4}$. For the provisional mixture, we begin checking at iteration two. We score with the final fitted parameters. All 60 grouping fits converged without a fallback. Of the 300 provisional fits across runs, stages, and folds, including reused first-stage records, 32 reached the limit before convergence.

We use the full $z_i$ coordinates with identity reference and strength $\nu_W$ if the pool has fewer than three images, the background variance is numerically zero, or no direction survives selection. For a pool smaller than $K_t$ with some positive $m_i$, we fit this full-dimensional model on the entire batch. If all $m_i=0$, the first group receives all conditional mass and every membership weight is zero. We floor the weighted mean denominator at $10^{-14}$, giving empty groups a zero mean and the reference covariance. Before normalizing mixture proportions, we floor component weights at $10^{-15}$ for screening and $10^{-12}$ for grouping.

In the original space we use double precision, symmetrize covariances before Cholesky factorization, and evaluate quadratic forms by triangular solves. For $L$ classes, factorization costs $O(Ld^3)$ and subsequent scoring costs $O(Ld^2)$ per query. Accumulating scatter for $K_t$ classes costs $O(|U_t|K_t d^2)$. Persistent class parameters occupy $d^2+d+1$ doubles per class, or 4.51 MiB at $d=768$ (901 MiB for 200 classes), excluding the shared matrix, feature cache, and workspace.

\subsection{Data splits and encoder adaptation}\label{sec:A.5}

\begin{table}[!t]
\centering
\caption{Class counts, base training images, and final query set sizes.}\label{tab:A2}

\begingroup
\setlength{\tabcolsep}{5pt}
\renewcommand{\arraystretch}{1.14}
\small
\begin{tabular}{@{}lccccc@{}}\toprule
\textbf{Dataset} & \textbf{Base classes} & \textbf{New per stage} & \textbf{Adaptation / memory} & \textbf{Final queries} & \textbf{Final novel queries} \\\midrule
CIFAR-100 & 50 & 10 & 25,000 / 20,000 & 10,000 & 1,000 \\
CUB-200-2011 & 100 & 20 & 2,996 / 2,500 & 5,794 & 570 \\
TinyImageNet & 100 & 20 & 50,000 / 40,000 & 10,000 & 1,000 \\
ImageNet-100 & 50 & 10 & 63,747 / 49,836 & 5,000 & 500 \\
\bottomrule\end{tabular}

\endgroup
\end{table}

Table~\ref{tab:A2} distinguishes the images used for adaptation from those used to build the base memory. The last column counts queries from classes introduced at $S_5$.
 
\textbf{Representation.} On CUB, Tiny, and IN100, we adapt DINO ViT-B/16 on all labeled base training images for 10 epochs with seed 42, AdamW, learning rate $10^{-3}$, batch size 128, microbatch size 12, and float32 arithmetic. BOFT uses block size 4, two butterfly factors, and dropout 0.1. We extract the 768-dimensional pooler output. For C100, we use archived 768-dimensional features from the base-adapted encoder. The archive omits the adapter and pooler checkpoints.

The encoder stays frozen after $S_0$. Class holdout applies to reference estimation and strength calibration on the base memory set, after encoder adaptation. Each calibration fold estimates the reference on the other classes. We then refit the reference on all base classes (Table~\ref{tab:A1}). At incremental stages the method receives neither the old/new image counts nor per-class sampling quotas.

\subsection{Evaluation and aggregation}\label{sec:A.6}

\textbf{Matching anonymous classes.} At discovery, the evaluator cross-tabulates $\arg\max_k q_{ik}$ against ground-truth labels for all novel support images, including those below the candidate threshold. The Hungarian algorithm~\citep{r17} gives a one-to-one mapping that stays fixed in later stages. Matching uses only support labels, and only the evaluator sees the mapping.

\textbf{Class scores.} Equation~\eqref{eq:6} ranks the active classes. At stages 1--4 the archived evaluator also compares their scores with a common standard Gaussian score that serves as a placeholder for all inactive classes. Ties favor historical, then current, then inactive classes. An inactive prediction counts as an error. Among the six complete variants in Table~\ref{tab:D12}, only the fully isotropic variant selected an inactive class, on 830 query evaluations across C100 and CUB, including 131 on newly introduced classes.

\textbf{Metrics.} All denotes accuracy on every class seen so far. For WCGT and VB-CGCD, Old covers the base classes and all previous increments, and New covers classes introduced in the current stage. Final accuracy refers to $S_5$, and the stage average weights $S_1$ through $S_5$ equally. For novel queries, we also report the true-class negative log likelihood per dimension $-s_y(x)/d$, the directional log density (Appendix~\ref{sec:B.3}), accuracy among novel classes $R$, and correct acceptance $Q(\alpha)$ (Appendix~\ref{sec:C.1}). Both $R$ and $Q$ use all true novel queries in the denominator. We set the diagnostic threshold for $Q$ on old queries after scoring, excluding the placeholder.

\textbf{Runs and aggregation.} WCGT uses initialization seeds 5500, 6500, and 7500 with common base features, class order, and stage splits. We average gaps from the displayed scores in Table~\ref{tab:1} equally over datasets (Appendix~\ref{sec:D.5}). We use full precision for individual runs and pair queries at the same memory state for controlled comparisons. Appendix~\ref{sec:D.8} varies the class order and support sets.

\clearpage
\section{Predicting within-class variation from limited observations}\label{sec:B}

\subsection{Relative variance in directions with little or no observed variation}\label{sec:B.1}

\begin{proof}[Proof of Proposition~\ref{prop:shape}]
Fix class $k$ with $N_k>0$ and a reference $C_j\succ0$, where $j\in\{T,W\}$.
Let $P\in\mathbb R^{d\times p}$ have orthonormal columns, and write
$C_P=P^\top C_jP$ and $S_P=P^\top S_kP$.
Projecting Eq.~\eqref{eq:3} gives
\[
  P^\top\hat\Sigma_{j,k}P
  =\beta_k\left(C_P+\frac{S_P}{\nu}\right).
\]
When $S_P=0$, trace normalization cancels the positive scalar $\beta_k$,
which proves Eq.~\eqref{eq:7}.
\end{proof}

The same calculation gives a bound when the observations vary slightly in the
chosen subspace. Suppose $0\preceq S_P\preceq\epsilon\nu C_P$ for some
$\epsilon\geq0$. Then
\[
  \beta_k C_P\preceq P^\top\hat\Sigma_{j,k}P
  \preceq(1+\epsilon)\beta_k C_P.
\]
The traces satisfy the corresponding scalar inequalities. Dividing the lower
matrix bound by the upper trace bound and conversely gives
\begin{equation}
  \frac{1}{1+\epsilon}\,\mathcal S(C_P)
  \preceq\mathcal S(P^\top\hat\Sigma_{j,k}P)
  \preceq(1+\epsilon)\,\mathcal S(C_P).
  \label{eq:bc-weak}
\end{equation}
The bound also covers full-rank scatter when its projection onto the chosen subspace is small relative to the transferred covariance.

\paragraph{What the shape loss measures.}
In Figure~\ref{fig:1}, we project independent queries and center them by
their true class. For a nonzero projected covariance $V$, let
$U=\mathcal S(V)$. Rescale the centered residuals to have second moment
$U$, and denote a resulting residual by $w$. For any $G\succ0$,
$\mathbb E[w^\top G^{-1}w]=\tr(G^{-1}U)$, so
\[
  -\frac{1}{p}\mathbb E\big[\log\mathcal N(w\mid 0,G)\big]
  =\frac{1}{2}\log(2\pi)+\frac{1}{2}L(G,U),
  \qquad L(G,U)=\frac{\log\det G+\tr(G^{-1}U)}{p}.
\]
This identity only requires a finite second moment. In particular, $U$ may
be singular for an individual class. The drop in mean shape loss from
$0.79885$ to $0.45887$ in Figure~\ref{fig:1} amounts to a gain of about
$0.170$ nats per dimension in this normalized subspace. The full scores
below use the estimated class centers and the original feature scale.

\paragraph{The optimal shared prediction.}
Condition on $\mathcal I=(P,C_W,C_T)$ and assume
$\bar U=\mathbb E[U\mid\mathcal I]\succ0$. Since $\tr U=p$, the same holds
for $\bar U$. For positive definite matrices $A,B$ of order $r$, define
\[
  \mathcal D(A,B)=\tr(B^{-1}A)-\log\det(B^{-1}A)-r.
\]
The eigenvalues $\lambda_i$ of $A^{1/2}B^{-1}A^{1/2}$ are positive and
$\mathcal D(A,B)=\sum_i(\lambda_i-1-\log\lambda_i)$. Each term is
nonnegative and vanishes only at $1$. Thus $\mathcal D(A,B)=0$ exactly
when $A=B$. For any prediction $G\succ0$ fixed given $\mathcal I$,
linearity in $U$ gives
\begin{align*}
  p\,\mathbb E[L(G,U)-L(\bar U,U)\mid\mathcal I]
    &=\log\det G-\log\det\bar U+\tr(G^{-1}\bar U)-p\\
    &=\mathcal D(\bar U,G).
\end{align*}
This proves Eq.~\eqref{eq:8} and uniqueness of the minimizer. The conditional risk is strictly lower for $G_W$ precisely when $\mathcal D(\bar U,G_W)<\mathcal D(\bar U,G_T)$. Figure~\ref{fig:1} compares the two losses on held-out queries (Appendix~\ref{sec:D.7}).

\subsection{Sufficient conditions for a gain in the true-class score}\label{sec:B.2}

The Gaussian score in Eq.~\eqref{eq:6}, including the common constant, is
\begin{equation}
  s_{j,k}(x)=-\frac{1}{2}\left[
    d\log(2\pi)+\log\det\hat\Sigma_{j,k}
    +(x-\hat\mu_k)^\top\hat\Sigma_{j,k}^{-1}(x-\hat\mu_k)
  \right].
  \label{eq:bc-gaussian}
\end{equation}
Fix the fitted memories and draw an independent query from class $k$.
Suppress $k$ and write $z=x-\hat\mu$, $A=\hat\Sigma_W$, $B=\hat\Sigma_T$,
and $\Delta=B^{-1}-A^{-1}$. The second moment
$M_z=\mathbb E[zz^\top]$ includes both the population covariance and the
outer product of the error in the estimated mean. Assume it is finite.
Taking expectations in Eq.~\eqref{eq:9} and adding and subtracting
$\tr(\Delta A)$ yields
\begin{equation}
  \begin{aligned}
    2\mathbb E[s_W(x)-s_T(x)]
      &=\log\frac{\det B}{\det A}+\tr(\Delta M_z)\\
      &=\mathcal D(A,B)+\tr\big[\Delta(M_z-A)\big].
  \end{aligned}
  \label{eq:bc-gain}
\end{equation}
For $A\ne B$, the first term is strictly positive. By the Frobenius
Cauchy--Schwarz inequality, the magnitude of the second term is at most
$\|\Delta\|_F\|M_z-A\|_F$. Hence a sufficient condition for $W$ to raise
the expected true-class score is
\[
  \|M_z-A\|_F<\frac{\mathcal D(A,B)}{\|\Delta\|_F}.
\]

We can also express the error in coordinates whitened by $A$. Let
$V_0=A^{1/2}B^{-1}A^{1/2}$ and $E=A^{-1/2}M_zA^{-1/2}-I_d$.
The error term in Eq.~\eqref{eq:bc-gain} is $\tr[(V_0-I_d)E]$.
In an orthonormal eigenbasis of $V_0$, every diagonal entry of $E$ has
magnitude at most its operator norm. Consequently,
\[
  2\mathbb E[s_W(x)-s_T(x)]
    \geq\mathcal D(A,B)-\|E\|_{\mathrm{op}}
         \sum_{i=1}^d|\lambda_i-1|,
\]
where $\lambda_i$ are the eigenvalues of $V_0$. A positive right-hand side therefore guarantees a higher expected true-class score under $W$.

\subsection{Separating direction from distance to the estimated center}\label{sec:B.3}

For a nonzero residual $z$, let $\rho=\|z\|$ and $v=z/\rho$.
Under a centered Gaussian with covariance $\Sigma$, integration in polar
coordinates gives the angular central Gaussian density of $v$ with
respect to surface area on the unit sphere~\citep{r8},
\begin{equation}
  p_{\angle}(v\mid\Sigma)
    =\int_0^\infty\mathcal N(\rho v\mid 0,\Sigma)\rho^{d-1}\,d\rho
    =\frac{\Gamma(d/2)}{2\pi^{d/2}}|\Sigma|^{-1/2}
      (v^\top\Sigma^{-1}v)^{-d/2}.
  \label{eq:bc-angular-density}
\end{equation}
Indeed, for $a>0$, the radial integral of
$\exp(-a\rho^2/2)\rho^{d-1}$ is $2^{d/2-1}\Gamma(d/2)a^{-d/2}$.
Multiplying $\Sigma$ by a positive scalar introduces two opposite powers
of that scalar in Eq.~\eqref{eq:bc-angular-density}, which cancel.
The direction still depends on the fitted center, shared by $W$ and $T$.

\paragraph{Two decompositions of the same gain.}
Using $A,B,V_0$ from Appendix~\ref{sec:B.2}, set
\[
  u=\frac{A^{-1/2}z}{\|A^{-1/2}z\|},\qquad
  h=u^\top V_0u,\qquad g=|V_0|^{1/d},\qquad
  \tau=\frac{z^\top A^{-1}z}{d}.
\]
Then $z^\top B^{-1}z/d=\tau h$. Define the directional gain $a$ and the
full gain $\ell$ in nats per dimension. Equations~\eqref{eq:bc-gaussian}
and~\eqref{eq:bc-angular-density} give
\begin{equation}
  \begin{aligned}
    a(x)&=\frac{1}{d}\log\frac{p_{\angle}(v\mid A)}{p_{\angle}(v\mid B)}
          =\frac{1}{2}\log\frac{h}{g},\\
    \ell(x)&=\frac{s_W(x)-s_T(x)}{d}
          =\frac{1}{2}\big[\tau(h-1)-\log g\big]
          =a(x)+f(\tau h)-f(\tau),\qquad
          f(t)=\frac{t-1-\log t}{2}.
  \end{aligned}
  \label{eq:bc-direction}
\end{equation}
The common polar Jacobian cancels, so $\ell-a$ is the gain in the conditional log density of the radius given the direction, per dimension. Table~\ref{tab:bc-score} compares this decomposition with $\ell=(c_k+\gamma_k)/d$ from Eq.~\eqref{eq:9}. We first average over novel queries in each stage of each run, then equally over stages, runs, and datasets.

\begin{table}[!t]
\centering
\caption{Mean gain in true-class log density at fixed transfer strength (nats per dimension).}
\label{tab:bc-score}
\small
\begin{tabular*}{\linewidth}{@{\extracolsep{\fill}}lrrrrr@{}}
\toprule
Strength & Normalizer & Quadratic term & Direction & Conditional radius & Full gain \\
\midrule
$\nu_W$ & $-0.184110$ & $0.342404$ & $0.036080$ & $0.122214$ & $0.158294$ \\
$\nu_T$ & $-0.201347$ & $0.325285$ & $0.024704$ & $0.099234$ & $0.123938$ \\
\bottomrule
\end{tabular*}
\end{table}

\paragraph{Measuring class-level directional gains.}
For the true class, write $L_j=\log\det\hat\Sigma_j$ and
$b_j=(-2s_j(x)-L_j)/d-\log(2\pi)$. By Eq.~\eqref{eq:bc-gaussian},
$b_j=z^\top\hat\Sigma_j^{-1}z/d$, so we can evaluate the directional gain
from the two log densities and log determinants alone,
\[
  a(x)=\frac{L_T-L_W}{2d}+\frac{1}{2}\log\frac{b_T}{b_W}.
\]
For Table~\ref{tab:4}, we average $a(x)$ over queries from each novel class at discovery and then over the three runs. The same 291 of 300 classes have a positive mean at both common strengths. This calculation uses all 768 dimensions and centers estimated from soft assignments. Figure~\ref{fig:1} evaluates relative variance in the 759 dimensions left uncovered by ten labeled examples per class.

\paragraph{A sufficient condition for a nonnegative directional gain.}
Suppose $\mathbb E[uu^\top]=I_d/d$. Let $w_i$ be the squared coordinates
of $u$ in an orthonormal eigenbasis of $V_0$. Then $\sum_iw_i=1$ and
$\mathbb E[w_i]=1/d$. Concavity of the logarithm gives
\[
  \mathbb E[\log h]
    =\mathbb E\!\left[\log\sum_iw_i\lambda_i\right]
    \geq\sum_i\mathbb E[w_i]\log\lambda_i=\log g.
\]
Thus $\mathbb E[a]\geq0$, with strict inequality if $u$ has nonzero
components in two eigenspaces with distinct eigenvalues on an event of
positive probability.

\subsection{How the initial score affects later recognition}\label{sec:B.4}

Under the active-class rule in Eq.~\eqref{eq:6}, consider a class $k$ first stored at stage $s$. Compare two memories that differ only in the covariance stored for $k$, with a common frozen encoder and label mapping. Let $H_{-k,t}(x)$ denote the highest score among all other active classes at stage $t\geq s$. The margin of $k$ satisfies
\[
  m_{W,t}(x)=s_{W,k}(x)-H_{-k,t}(x)
     =m_{T,t}(x)+c_k+\gamma_k(x).
\]
The score difference for $k$ persists at every stage. A query from $k$ is
corrected at stage $t$ whenever
$s_{T,k}(x)<H_{-k,t}(x)<s_{W,k}(x)$. As competitors accumulate and their
scores remain fixed, $H_{-k,t}(x)$ is nondecreasing in $t$. A strict win
for $W$ at stage $t$ therefore implies a strict win at every stage from
$s$ through $t$. Ties follow the evaluation rule in
Appendix~\ref{sec:A.6}.

Figure~\ref{fig:6} tracks the same queries across stages. Appendix~\ref{sec:D.9} also compares independently evolving streams, where the classes stored early can affect how the model estimates subsequent competitors.

\section{Ranking novel and old queries under a false acceptance constraint}\label{sec:C}

\subsection{Correct acceptance and the role of the threshold}\label{sec:C.1}

Consider one stage of one run. Let $\mathcal X$ and $\mathcal O$ be the
held-out queries from the current novel classes and the old classes,
respectively, with sizes $n_n$ and $n_o$. We compare two estimates of the current novel class distributions at a common transfer strength. The reference covariances have equal trace. Both estimates use the same incoming memory, assignments, centers, evaluation mapping, and queries.

For $j\in\{T,W\}$, let $i_j(x)$ be the candidate novel class and $D_j(x)$
its margin over the best old class,
\[
  i_j(x)=\operatorname*{arg\,max}_{k\in\mathcal N_t}d_{j,k}(x),
  \qquad D_j(x)=d_{j,i_j(x)}(x),\qquad d_{j,k}(x)=s_{j,k}(x)-H(x).
\]
We resolve ties between classes using the same fixed rule for both
memories. For a cap $0\leq\alpha<1$ on the old-class false acceptance rate,
set $b=\lfloor\alpha n_o\rfloor$ and let $q_j$ be the $(b+1)$st largest
$D_j(o)$ over $o\in\mathcal O$. A query is accepted as novel if its
margin strictly exceeds $q_j$. This admits at most $b$ old queries and
keeps tied margins together. Define
\begin{equation}
  I_j(x)=\mathbf 1\{i_j(x)=y_x\},\qquad
  J_j(x)=\mathbf 1\{D_j(x)>q_j\},\qquad
  Q_j(\alpha)=\frac{1}{n_n}\sum_{x\in\mathcal X} I_j(x)J_j(x).
  \label{eq:bc-accept}
\end{equation}
A correct acceptance requires both the correct novel candidate and a margin above the threshold. Figure~\ref{fig:3} and Table~\ref{tab:4} use $\nu_W$ for both memories. For the acceptance analysis, we set $\alpha=5\%$ and obtain the global thresholds from labeled old queries. Optimizing the class-specific thresholds also uses novel query labels (Appendix~\ref{sec:C.3}). The model predicts classes using Eq.~\eqref{eq:6}.

\paragraph{Queries assigned to the correct novel class by both memories.}
Let $\mathcal G=\{x\in\mathcal X\mid I_T(x)=I_W(x)=1\}$, and write
$\eta_j(x)=D_j(x)-q_j$. For $x\in\mathcal G$, the old-class score $H(x)$
cancels. Equation~\eqref{eq:bc-direction} then gives
\begin{equation}
  \eta_W(x)=\eta_T(x)+d\,\ell(x)-(q_W-q_T).
  \label{eq:bc-shift}
\end{equation}
If $T$ rejects $x$, then $W$ correctly accepts it exactly when
$d\,\ell(x)>q_W-q_T-\eta_T(x)$. Splitting the sum in Eq.~\eqref{eq:bc-accept} gives
\begin{equation}
  n_n(Q_W-Q_T)
   =\sum_{x\in\mathcal G}\big[J_W(x)-J_T(x)\big]
    +\sum_{x\in\mathcal X\setminus\mathcal G}
       \big[I_W(x)J_W(x)-I_T(x)J_T(x)\big].
  \label{eq:bc-joint}
\end{equation}
The first sum counts gains net of losses among queries in $\mathcal G$.
Dividing this sum by \emph{all} $n_n$ novel queries gives the contribution
of $\mathcal G$ to the change in $Q$. At $\nu_W$ and $\alpha=5\%$, this
contribution averages 6.00 of the 7.70 percentage points gained.

\paragraph{Accuracy under the default decision rule.}
Let $R$ denote accuracy when choosing only among the current novel
classes. Of the queries counted as correct in $R$, some are assigned to
an old class or to a placeholder by the full evaluator
(Appendix~\ref{sec:A.6}). Let $L_H$ and $L_P$ be the corresponding
counts divided by $n_n$. Partitioning the queries by their
final predicted label gives $\mathrm{New}=R-L_H-L_P$. In the paired
comparison at $\nu_W$, $R$ rises from $85.44\%$ to $87.77\%$ and
$\mathrm{New}$ from $48.05\%$ to $79.34\%$. In percentage points, the
difference between $W$ and $T$ is
\[
  \Delta\mathrm{New}=\Delta R-\Delta L_H-\Delta L_P
    \simeq 2.330+28.959+0.005=31.294.
\]
Appendix~\ref{sec:D.1} describes how we pair the two estimates at each of the five stages.

\subsection{Proof of the lower bound on the number of novel queries}\label{sec:C.2}

The proof holds for any common threshold $q_W$ that accepts at most
$b$ old queries. Define the queries with a correct candidate under $T$, the subset
correctly accepted by $W$, and the old queries assigned to candidate $k$
under $T$ by
\[
  \mathcal H_{\mathrm{hit}}=\{x\in\mathcal X\mid i_T(x)=y_x\},\qquad
  X=\{x\in\mathcal G\mid D_W(x)>q_W\},\qquad
  \mathcal O_k=\{o\in\mathcal O\mid i_T(o)=k\}.
\]
Thus $M=|X|$. Let $F(b)$ be the largest number of queries in
$\mathcal H_{\mathrm{hit}}$ that $T$ can accept with at most $b$ old
queries, using a separate threshold for each $i_T$ and keeping each
candidate fixed. For $x\in X$ with $k=y_x$, define
\begin{equation}
  \mathcal R(x)=
    \{o\in\mathcal O_k\mid D_W(o)\leq q_W,\ D_T(o)\geq D_T(x)\},
  \qquad X^*=\{x\in X\mid\mathcal R(x)\ne\varnothing\}.
  \label{eq:bc-events}
\end{equation}

\begin{proof}[Proof of Theorem~\ref{thm:rank}]
For each class $k$, take the largest $D_T(o)$ among old queries in
$\mathcal O_k$ rejected by $W$. Use this value as the threshold for $T$
and require a strictly larger margin to accept a query. If there is no
such old query, accept the whole group. Every old query accepted by
these thresholds is also accepted by $W$, so the total cost is at most
$b$. Since $X\subseteq\mathcal H_{\mathrm{hit}}$, at most $F(b)$ members
of $X$ pass these thresholds. Every member of $X$ that fails has at least
one old query in $\mathcal R(x)$, including the case of a tie under $T$.
Hence $|X^*|\geq\max\{M-F(b),0\}$.

For any $x\in X^*$, set $k=y_x$ and choose $o\in\mathcal R(x)$. Then
\begin{align*}
  d_{W,k}(x)&=D_W(x)>q_W\geq D_W(o)\geq d_{W,k}(o),\\
  d_{T,k}(o)&=D_T(o)\geq D_T(x)=d_{T,k}(x).
\end{align*}
Subtracting Eq.~\eqref{eq:9} for $o$ from the same equation for $x$
eliminates $c_k$ and gives
\[
  \gamma_k(x)-\gamma_k(o)>d_{T,k}(o)-d_{T,k}(x)\geq0,
\]
as asserted in Eq.~\eqref{eq:10}. The first line allows $i_W(o)\ne k$.
\end{proof}

\paragraph{Counting distinct queries.}
The last two columns of Table~\ref{tab:4} report the lower bound $\max\{M-F(b),0\}/n_n$ and the observed fraction $|X^*|/n_n$. We compute both in each stage of each run before averaging the 15 values per dataset. Each novel query counts once, regardless of how many old queries satisfy Eq.~\eqref{eq:bc-events}. The same old query may qualify for several novel queries.

\paragraph{Which directions can reverse the order?}
Write $B_k^{-1/2}A_kB_k^{-1/2}=U\diag(\lambda_i)U^\top$ and
$v=U^\top B_k^{-1/2}(x-\hat\mu_k)$. Equation~\eqref{eq:9} gives
\[
  2\gamma_k(x)=\sum_{i=1}^d(1-\lambda_i^{-1})v_i^2.
\]
In coordinates whitened by $B_k$, $W$ penalizes displacements less along
axes with $\lambda_i>1$ and more along those with $\lambda_i<1$.
Two queries at the same distance from the center can consequently
receive different score increments.

\subsection{Computing the optimum over class-specific thresholds}\label{sec:C.3}

For each novel class $k$, sort the $n_k$ queries of true class $k$ in
$\mathcal H_{\mathrm{hit}}$ by decreasing $d_{T,k}$, and write $v_{km}$
for the $m$th largest margin. Define the minimum cost in old queries by
\begin{equation}
  C_k(0)=0,\qquad
  C_k(m)=\#\{o\in\mathcal O_k\mid D_T(o)\geq v_{km}\},
  \qquad 1\leq m\leq n_k.
  \label{eq:bc-cost}
\end{equation}
Accepting at least $m$ correct queries in this class requires admitting
the entire block at $v_{km}$ and all larger margins. A strict threshold
immediately below $v_{km}$ achieves this cost on the finite query set.
For $m=0$, we can reject the whole group.

The sets $\mathcal O_k$ are disjoint. We therefore allocate the budget by
dynamic programming, as in optimal local rejection~\citep{r10}. Index the
$K_t$ novel classes from $1$ to $K_t$. For each integer $0\leq u\leq n_o$,
initialize $F_0(u)=0$ and compute
\begin{equation}
  F_k(u)=\max_{\substack{0\leq m\leq n_k\\ C_k(m)\leq u}}
    \left\{F_{k-1}\big(u-C_k(m)\big)+m\right\}.
  \label{eq:bc-dp}
\end{equation}
Every set of thresholds incurs at least the cost in Eq.~\eqref{eq:bc-cost}
for each of its accepted counts, so the recurrence bounds its total count
from above. Conversely, each allocation in the recurrence is feasible
using the thresholds just described. Ties can only increase the number
admitted for a given allocation. Thus $F(u)=F_{K_t}(u)$ exactly. Query
labels enter this calculation only to evaluate the best attainable count.

\paragraph{An analogous bound for old queries.}
Let $O^*=\bigcup_{x\in X}\mathcal R(x)$ and
$b^*(M)=\min\{u\mid F(u)\geq M\}$. Within each class represented in $X$,
accept down to and including the smallest $T$ margin of its members.
Reject all other classes. These thresholds admit every member of $X$.
Each old query admitted is either accepted by $W$ or belongs to $O^*$,
so $b^*(M)\leq b+|O^*|$. Consequently,
\[
  |O^*|\geq\max\{b^*(M)-b,0\}.
\]
Table~\ref{tab:bc-bounds} reports both bounds for CUB. At $\nu_W$, the
mean of $b/n_o$ is $4.9869\%$ because the budget is integral. Matching
$M$ with class-specific thresholds for $T$ requires an average false
acceptance rate of $22.5106\%$.

\paragraph{Allowing the candidate to change.}
Consider any nondecreasing function $f_k$ of each margin $d_{T,k}$.
Select the class maximizing $f_k(d_{T,k})$ and accept only above a common
threshold. To bound the number of correct acceptances, compute $v_{km}$
using \emph{all} novel queries with true class $k$, retaining the original
sets $\mathcal O_k$ for the costs. Correctly accepting $m$ queries of
class $k$ requires accepting one with $d_{T,k}\leq v_{km}$. By
monotonicity, the transformed score for $k$ exceeds the threshold on
every old query counted by $C_k(m)$. The costs remain necessary, so
Eq.~\eqref{eq:bc-dp} yields an upper bound $F_{\mathrm{all}}(b)$ on correct acceptances when the candidate can change.

Table~\ref{tab:bc-bounds} averages the percentages over 15 stage and run combinations. The two lower bounds count distinct novel and old queries, respectively.

\begin{table}[!t]
\centering
\caption{Lower bounds on ranking improvements on CUB at a $5\%$ false acceptance limit.}
\label{tab:bc-bounds}
\small
\begin{tabular*}{\linewidth}{@{\extracolsep{\fill}}lrrrrrrr@{}}
\toprule
 & \multicolumn{3}{c}{Novel queries, fixed $T$ candidate}
 & \multicolumn{2}{c}{Old queries}
 & \multicolumn{2}{c}{All novel queries} \\
\cmidrule(lr){2-4}\cmidrule(lr){5-6}\cmidrule(l){7-8}
Strength & $F(b)/n_n$ & $M/n_n$ & Lower bound
 & $b^*(M)/n_o$ & Lower bound & $F_{\mathrm{all}}(b)/n_n$ & $Q_W$ \\
\midrule
$\nu_W$ & 65.03 & 74.76 & 9.73 & 22.51 & 17.52 & 73.93 & 76.04 \\
$\nu_T$ & 65.74 & 74.14 & 8.40 & 19.44 & 14.45 & 76.63 & 75.58 \\
\bottomrule
\end{tabular*}
\end{table}

The three bars in Figure~\ref{fig:3}(b) report $Q_T$, $F(b)/n_n$, and $M/n_n$. The last bar counts a correct acceptance by $W$ only when $T$ also selects the correct novel candidate. On CUB, $M>F(b)$ in all 15 comparisons at each strength. When candidates can change, $Q_W$ exceeds $F_{\mathrm{all}}(b)/n_n$ in 13 of 15 comparisons at $\nu_W$, with a mean difference of 2.10 percentage points over all 15, computed before rounding.

\subsection{Effects of class offsets and covariance rescaling}\label{sec:C.4}

\paragraph{Changing only the Gaussian normalizers.}
A common offset to all novel scores shifts both $D_j$ and $q_j$ by the
same amount and leaves $Q_j$ unchanged. Offsets specific to each class
can also change the winning candidate. To isolate the normalizer in
Eq.~\eqref{eq:9}, keep the quadratic penalties from $T$ and substitute
the normalizers from $W$. Define
\[
  V_k(x)=d_{T,k}(x)+c_k,\qquad L(x)=V_{i_T(x)}(x),\qquad
  \widetilde D(x)=\max_k V_k(x)\geq L(x).
\]
Let $q_L$ be the $(b+1)$st largest $L(o)$ among old queries. Monotonicity
of the order statistic gives $\widetilde q\geq q_L$ for the corresponding
threshold on $\widetilde D$. To accept a novel query correctly, its
adjusted true-class margin must clear this threshold and be at least
$L(x)$. The resulting correct acceptance rate therefore satisfies
\begin{equation}
  \widetilde Q(\alpha)\leq U_c,\qquad
  U_c=\frac{1}{n_n}\sum_{x\in\mathcal X}
    \mathbf 1\{V_{y_x}(x)>q_L,\ V_{y_x}(x)\geq L(x)\}.
  \label{eq:bc-normalizer}
\end{equation}
The bound $U_c$ applies to the class offsets $c_k$ induced by the change of Gaussian normalizers.

Consider any query correctly accepted by $W$ that fails the test in
Eq.~\eqref{eq:bc-normalizer}. Write $y=y_x$. If $V_y(x)<L(x)$, then
the winning class under $W$ satisfies
\[
  \gamma_y(x)-\gamma_{i_T(x)}(x)\geq L(x)-V_y(x)>0.
\]
If $V_y(x)\leq q_L$, at least one of the $b+1$ old queries with largest
$L(o)$ is rejected by $W$. For such an $o$,
$d_{W,y}(x)>D_W(o)\geq d_{W,i_T(o)}(o)$, so
\[
  \gamma_y(x)-\gamma_{i_T(o)}(o)>L(o)-V_y(x)\geq0.
\]
Thus at least a fraction $\max\{Q_W-U_c,0\}$ of all novel queries need
the quadratic term to win one of these comparisons. This result
includes comparisons between two novel classes on the same query.
Theorem~\ref{thm:rank} concerns a novel and an old query competing for
the same candidate under $T$.

Table~\ref{tab:bc-normalizer} compares the observed rates with $U_c$ at a $5\%$ false acceptance limit. Each block uses a common transfer strength.

\begin{table}[!t]
\centering
\caption{Correct acceptance and the upper bound for replacing the Gaussian normalizers (\%).}
\label{tab:bc-normalizer}
\small
\begin{tabular*}{0.88\linewidth}{@{\extracolsep{\fill}}lrrrrrr@{}}
\toprule
 & \multicolumn{3}{c}{Common strength $\nu_W$}
 & \multicolumn{3}{c}{Common strength $\nu_T$} \\
\cmidrule(lr){2-4}\cmidrule(l){5-7}
Dataset & $Q_T$ & $U_c$ & $Q_W$ & $Q_T$ & $U_c$ & $Q_W$ \\
\midrule
C100  & 84.95 & 85.25 & 88.50 & 87.79 & 87.85 & 84.18 \\
Tiny  & 74.07 & 71.75 & 77.14 & 73.73 & 70.93 & 75.17 \\
IN100 & 86.43 & 84.69 & 90.53 & 87.92 & 86.47 & 89.72 \\
CUB   & 55.96 & 55.90 & 76.04 & 56.39 & 56.28 & 75.58 \\
\midrule
Mean  & 75.35 & 74.40 & 83.05 & 76.46 & 75.38 & 81.16 \\
\bottomrule
\end{tabular*}
\end{table}

We allow a tolerance of $10^{-9}$ in favor of the adjusted scores in both inequalities. At $\nu_W$, $Q_W$ exceeds $U_c$ in all 60 comparisons, by 8.65 percentage points on average.

\paragraph{Pairwise ranking accuracy in Table~\ref{tab:4}.}
For this statistic, both memories must select the same candidate $k$ for
both images, and $k$ must be the true class of the novel query. We
include every such pair, irrespective of the final predictions or
acceptance decisions. More precisely, let
\begin{equation}
  \mathcal P_k=\{x\in\mathcal G\mid y_x=k\}
       \times\{o\in\mathcal O_k\mid i_W(o)=k\},\qquad
  \mathcal P=\bigcup_{k\in\mathcal N_t}\mathcal P_k.
  \label{eq:bc-pairs}
\end{equation}
For $j\in\{T,W\}$, the fraction of correctly ordered pairs, counting a
tie as half, is
\begin{equation}
  \operatorname{Acc}_{\mathrm{pair}}(j)
   =\frac{1}{|\mathcal P|}\sum_{(x,o)\in\mathcal P}
    \left(\mathbf 1\{D_j(x)>D_j(o)\}
          +\tfrac12\mathbf 1\{D_j(x)=D_j(o)\}\right).
  \label{eq:bc-pair-accuracy}
\end{equation}
The offset $c_k$ cancels within each pair. This pair statistic fixes
$i_W(o)=k$ and uses no threshold. Equation~\eqref{eq:bc-events} allows
the candidate for the old query to change but requires $W$ to reject it.
Since queries can enter multiple pairs, we compute pairwise accuracy separately for each stage and run and weight these accuracies equally.

\paragraph{Best possible ranking after rescaling each covariance.}
For a fixed candidate $k$, replace $B_k$ by $a_k B_k$ with $a_k>0$ and
allow any additional class offset. Keep the candidate assignments and
$H$ fixed. For $(x,o)\in\mathcal P_k$, write
$\Delta s_T=s_{T,k}(x)-s_{T,k}(o)$ and $\Delta H=H(x)-H(o)$.
Both the normalizer and the additional offset cancel between the two
queries, so the difference in their adjusted margins is
\begin{equation}
  \widetilde D_{a_k}(x)-\widetilde D_{a_k}(o)
       =\frac{\Delta s_T}{a_k}-\Delta H.
  \label{eq:bc-scale}
\end{equation}
Its sign can change only at positive breakpoints
$a_k=\Delta s_T/\Delta H$ with $\Delta H\ne0$. For each class, we start
just above zero, sweep the breakpoints in increasing order, and process
all changes at a common breakpoint together. At the breakpoint, the
total contribution of the tied pairs is the mean of their contributions
on the two sides. Hence an optimum occurs in an interval between
breakpoints or in one of the two outer intervals. Pairs tied at every
scale always contribute half. We sum the optimal counts over classes
and divide by $|\mathcal P|$ to obtain the maximum ranking accuracy
for this family.

We use query labels to optimize the scale of each class after evaluation (Table~\ref{tab:D10}). On CUB at $\nu_W$, $W$ exceeds this optimum in all 15 comparisons, averaging $96.74\%$ against $95.63\%$ for rescaled $T$.

\begin{table}[!t]
\centering
\caption{Correct acceptance at four false acceptance limits with transfer strength $\nu_W$.}
\label{tab:bc-caps}
\small
\begin{tabular*}{0.9\linewidth}{@{\extracolsep{\fill}}crrrr@{}}
\toprule
Cap $\alpha$ & $Q_T$ (\%) & $Q_W$ (\%) & Gain (pp) & Contribution of $\mathcal G$ (pp) \\
\midrule
$1\%$  & 64.28 & 74.31 & 10.03 & 9.08 \\
$2\%$  & 69.87 & 78.55 &  8.68 & 7.48 \\
$5\%$  & 75.35 & 83.05 &  7.70 & 6.00 \\
$10\%$ & 78.55 & 85.42 &  6.86 & 4.86 \\
\bottomrule
\end{tabular*}
\end{table}

\subsection{From the rank of a query to correct acceptance}\label{sec:C.5}

For a novel query $x$ of true class $k$, define
\[
  r_j(x)=\frac{1}{n_o}\#\{o\in\mathcal O\mid D_j(o)\geq d_{j,k}(x)\}.
\]
When $i_j(x)=k$, $r_j(x)$ is the smallest old-class false acceptance
rate compatible with accepting $x$ under a common threshold. Every old
query with a margin at least as large as that of $x$ must also be
accepted. Placing the threshold just below that margin achieves the
minimum. Thus
\begin{equation}
  Q_j(\alpha)=\frac{1}{n_n}\sum_{x\in\mathcal X}
                 I_j(x)\,\mathbf 1\{r_j(x)\leq\alpha\}.
  \label{eq:bc-rank-rate}
\end{equation}
For $x\in\mathcal G$, the condition $r_W(x)\leq\alpha<r_T(x)$
characterizes exactly the gains in correct acceptance at this cap.
Equation~\eqref{eq:bc-joint} also subtracts the losses.

\paragraph{The two images in Figure~\ref{fig:3}(a).}
In the first CUB stage of the run with seed 5500, both memories select
class 105 as the novel candidate for both queries. The novel query
rises from rank 717 to 228 among all 3,497 queries. Of the 2,929 old
queries, 335 precede it under $T$ and only two under $W$. The minimum
false acceptance rate therefore falls from $11.44\%$ to $0.07\%$.
The illustrated old query moves from rank 374 to 819 overall, or
from rank 77 to 282 among old queries. With $b=\lfloor 0.05\times
2{,}929\rfloor=146$, $T$ accepts the old query and rejects the novel
one, while $W$ makes both decisions correctly. Figure~\ref{fig:5}(a)
shows the same run under the default decision rule. Its panel (b)
illustrates four other queries.

\paragraph{Sensitivity to the cap.}
With the scores fixed at $\nu_W$, $W$ improves correct acceptance on all four datasets at every cap in Table~\ref{tab:bc-caps}. The mean gain grows from 6.86 to 10.03 percentage points as the cap tightens from 10\% to 1\%. The contribution of queries with a correct candidate under both memories rises from 4.86 to 9.08 points. We compute both gains before rounding, dividing the first sum in Eq.~\eqref{eq:bc-joint} by $n_n$ for the last column.

\begingroup
\renewcommand{\arraystretch}{1.14}
\section{Supplementary experiments}\label{sec:D}

\subsection{Changing the shared covariance and transfer strength separately}\label{sec:D.1}

To isolate the choice of covariance at a single update, we start each stage from WCGT's incoming memory and the groups it forms with $I$. We vary the estimate for the current novel classes, keeping memberships, centers, scatter matrices, label mapping, and queries fixed. Only the WCGT update carries over to the next stage. We average rates and scores over five stages and three runs within each dataset, then weight the four datasets equally.

We form $C_T$ by shrinking the covariance of globally centered base features
and rescaling it to match the trace of $C_W$. For each covariance we
calibrate its own strength on base classes by Eq.~\eqref{eq:4}
(Appendix~\ref{sec:A.1}). Crossing the two choices in Eq.~\eqref{eq:3} gives
\begin{equation}
  \hat\Sigma_k^{ab}=\frac{S_k+\nu_b C_a}{N_k+\nu_b},
  \qquad a,b\in\{W,T\}.
  \label{eq:d-cross}
\end{equation}
The first letter selects the covariance and the second selects the strength. In Table~\ref{tab:4} and Figures~\ref{fig:3} and~\ref{fig:5}, we compare $TW$ and $WW$, denoted by $T$ and $W$ in Section~\ref{sec:4.2}. At the common strength $\nu_W$, the two estimates have equal trace for each novel class. The comparison of $TT$ and $WW$ uses each covariance's own calibrated strength.

Table~\ref{tab:D1} reports the true-class negative log likelihood (NLL) in nats per dimension and recognition rates in percent. For novel queries, $R$ measures accuracy among novel classes, and $Q(\alpha)$ additionally requires acceptance at the false acceptance limit $\alpha$ (Appendix~\ref{sec:C.1}). Each pair in the lower panel gives the change in $Q$ in percentage points when switching from $T$ to $W$, first at $\nu_W$ and then at $\nu_T$.

\begin{table}[!t]
\centering
\caption{Effects of shared covariance and transfer strength on a single memory update.}
\label{tab:D1}
\small
\begin{tabular*}{\linewidth}{@{\extracolsep{\fill}}lrrrrrr@{}}
\toprule
Estimate & NLL & $R$ & New & Old & All & $Q(5\%)$ \\
\midrule
$WW$ & 0.44495 & 87.77 & 79.34 & 85.13 & 84.37 & 83.05 \\
$WT$ & 0.43777 & 87.95 & 81.32 & 83.87 & 83.53 & 81.16 \\
$TW$ & 0.60325 & 85.44 & 48.05 & 86.17 & 81.28 & 75.35 \\
$TT$ & 0.56171 & 85.68 & 54.11 & 86.12 & 82.02 & 76.46 \\
\bottomrule
\end{tabular*}
\par\medskip
\begin{tabular*}{\linewidth}{@{\extracolsep{\fill}}lcccc@{}}
\toprule
Dataset & $1\%$ & $2\%$ & $5\%$ & $10\%$ \\
\midrule
C100  & $+7.31/-5.60$   & $+4.53/-5.78$   & $+3.55/-3.61$   & $+3.05/-0.85$ \\
Tiny  & $+3.26/-0.17$   & $+3.36/+0.69$   & $+3.07/+1.44$   & $+2.88/+1.94$ \\
IN100 & $+4.11/-2.80$   & $+4.16/-1.27$   & $+4.11/+1.80$   & $+4.23/+2.83$ \\
CUB   & $+25.45/+23.89$ & $+22.67/+21.48$ & $+20.07/+19.19$ & $+17.31/+16.79$ \\
\midrule
Mean & $+10.03/+3.83$ & $+8.68/+3.78$ & $+7.70/+4.71$ & $+6.86/+5.18$ \\
Mean without CUB & $+4.89/-2.86$ & $+4.02/-2.12$ & $+3.57/-0.12$ & $+3.38/+1.31$ \\
\bottomrule
\end{tabular*}
\end{table}

At $\nu_W$, replacing $T$ with $W$ improves $R$ by 2.33 percentage points and $Q(5\%)$ by 7.70 points. The gain in correct acceptance is positive on all four datasets and averages 3.57 points excluding CUB. At $\nu_T$, the mean gain is 4.71 points overall and $-0.12$ excluding CUB. On C100 at $\nu_T$, $W$ lowers true-class NLL while correct acceptance falls by 3.61 points. In 577 of the 917 cases where both estimates select the correct candidate and only $T$ accepts it, the increase in the threshold outweighs a gain in the true-class score (Eq.~\eqref{eq:bc-shift}).

\paragraph{Interaction between the two choices.}
To summarize the difference between $TT$ and $WW$ for a metric $Y$, we
average the effect of each factor over the two possible orders of changing
the factors. The two contributions sum to $Y_{WW}-Y_{TT}$,
\begin{equation}
  \begin{aligned}
    \Delta_C&=\tfrac12\big[(Y_{WW}-Y_{TW})+(Y_{WT}-Y_{TT})\big],\\
    \Delta_\nu&=\tfrac12\big[(Y_{WW}-Y_{WT})+(Y_{TW}-Y_{TT})\big].
  \end{aligned}
  \label{eq:d-interaction}
\end{equation}
For $Q(5\%)$, the covariance and strength contribute 6.202 and 0.394
points, respectively, to the 6.596-point gain. The small average effect
of strength reflects opposite changes. Switching from $\nu_T$ to $\nu_W$
adds 1.891 points with $W$ and costs 1.102 points with $T$. The difference
of 2.993 points is also the change in the effect of the covariance
between the two strengths.

\subsection{An independently calibrated isotropic covariance}\label{sec:D.2}

We replace the reference in Eq.~\eqref{eq:3} with $C_I=\tr(C_W)I_d/d$, preserving the mean within-class variance of the base data. With this reference, differences in variance across directions come entirely from the observed scatter. We calibrate $\nu_I$ on base classes and use the histories and memberships from Appendix~\ref{sec:D.1}. Table~\ref{tab:D2} gives rates in percent and differences in percentage points.

\begin{table}[!t]
\centering
\caption{Correct acceptance at a 5\% false acceptance limit with independently calibrated strengths.}
\label{tab:D2}
\small
\begin{tabular*}{\linewidth}{@{\extracolsep{\fill}}lrrrrr@{}}
\toprule
Dataset & $I,\nu_I$ & $T,\nu_T$ & $W,\nu_W$ & $W-I$ & $W-T$ \\
\midrule
C100  & 87.63 & 87.79 & 88.50 & $+0.87$ & $+0.71$ \\
Tiny  & 70.35 & 73.73 & 77.14 & $+6.79$ & $+3.41$ \\
IN100 & 87.81 & 87.92 & 90.53 & $+2.72$ & $+2.61$ \\
CUB   & 70.24 & 56.39 & 76.04 & $+5.79$ & $+19.64$ \\
\midrule
Mean  & 79.01 & 76.46 & 83.05 & $+4.04$ & $+6.60$ \\
\bottomrule
\end{tabular*}
\end{table}

With each strength calibrated separately, $W$ improves $Q(5\%)$ over $I$ on all four datasets, by 4.04 points on average. The mean gain over $T$ is 6.60 points. On CUB, $I$ alone exceeds $T$ by 13.85 points. The largest gain over $I$ occurs on Tiny. Of the 6.79 points gained, 2.23 come from queries accepted by only one estimate and 4.56 from differences in the predicted class among queries both accept.

\subsection{Grouping and memory estimation with a common candidate pool}\label{sec:D.3}

Table~\ref{tab:2} compares two complete streams, each with its own history. In Table~\ref{tab:D3}, we compare four ways to update the same incoming memory at each stage. The variant using $W$ throughout supplies the historical class scores and screening probabilities. We fix the strength at $\nu_W$ for all four combinations of grouping and memory estimation.

Before selecting the grouping subspace, we either whiten the features with $C_W$ or scale all directions equally with $C_I$. For each grouping, we estimate the current class distributions in the original feature space using $W$ or $I$, with common memberships, centers, scatter matrices, and label mapping. Thus $W/I$ denotes grouping with $W$ and estimating only the new distributions with $I$.

For the pair counts we restrict attention to true novel examples in the
candidate pool and assign each to its most probable group under $q_{ik}$.
A split occurs when two images of the same class go to different groups.
A mixed pair consists of two images in the same group that belong to
different classes. Let $n_c$ count pairs from the same class, $n_g$ pairs
in the same group and $n_{cg}$ pairs satisfying both conditions. We
compute the split rate $1-n_{cg}/n_c$ and the mixed-pair rate
$1-n_{cg}/n_g$ separately in each stage and run before averaging.

\begin{table}[!t]
\centering
\caption{Grouping errors and novel-class accuracy (\%) on a common candidate pool.}
\label{tab:D3}
\small
\begin{tabular*}{\linewidth}{@{\extracolsep{\fill}}lrrrrrrrr@{}}
\toprule
& \multicolumn{2}{c}{Split pairs} & \multicolumn{2}{c}{Mixed pairs}
& \multicolumn{4}{c}{New by grouping / memory} \\
\cmidrule(lr){2-3}\cmidrule(lr){4-5}\cmidrule(l){6-9}
Dataset & $W$ & $I$ & $W$ & $I$ & $W/W$ & $W/I$ & $I/W$ & $I/I$ \\
\midrule
C100  & 12.19 & 8.61  & 17.71 & 10.73 & 80.37 & 65.11 & 83.77 & 68.27 \\
Tiny  & 27.60 & 23.73 & 44.37 & 30.89 & 71.11 & 45.84 & 74.25 & 48.20 \\
IN100 & 11.66 & 8.65  & 18.95 & 12.00 & 84.33 & 77.95 & 86.40 & 80.89 \\
CUB   & 13.79 & 16.96 & 18.20 & 22.14 & 77.10 &  6.95 & 74.66 &  7.03 \\
\bottomrule
\end{tabular*}
\end{table}

With $I$ for grouping, both rates fall on C100, Tiny and IN100 and rise
on CUB (Table~\ref{tab:D3}). To check whether the number of retained
directions or their subsequent scaling explains the result, we also
fix the dimension for both methods to that selected with $W$ and remove
the extra spectral rescaling in Appendix~\ref{sec:A.3}. The initial
transformations still differ. Both error rates change in the same
direction as before on each dataset. With $W$ for memory, the resulting
New differences for $I$ minus $W$ grouping are $+3.37$, $+2.64$, $+1.45$
and $-3.09$ points on C100, Tiny, IN100 and CUB, respectively.

For either grouping, using $W$ to store the new distributions yields higher New accuracy than using $I$ on all four datasets. The gap is largest on CUB. With memberships and centers fixed, the choice of covariance changes how strongly each novel class competes with the stored classes through the two terms in Eq.~\eqref{eq:9}.

\subsection{Memory estimation with fewer support images}\label{sec:D.4}

Table~\ref{tab:3} and Figure~\ref{fig:4} isolate memory estimation by reusing the groups formed with $W$ at $S_1$ and $S_3$. The variant using $W$ throughout supplies the incoming memory, memberships, and class mapping. Screening and grouping use the full batch. We vary the covariance estimate for these groups and, in Figure~\ref{fig:4}, the fraction of examples used to estimate each distribution. Four datasets, two stages, and three runs give 24 matched comparisons at full support.

The last row of Table~\ref{tab:3} uses $W$ for both grouping and storage. Over the same stages, WCGT groups with $I$ and averages 81.31\% New, 86.96\% Old, and 86.09\% All.

\paragraph{Where the errors go.}
Each adaptive estimate in Table~\ref{tab:3} uses its own strength calibrated on base classes. For $I$, $T$, and $W$, respectively, accuracy among novel classes is 81.44\%, 82.52\%, and 86.22\%. The larger separation in New arises when old classes compete for the same queries. Averaged over the 24 comparisons, the fractions of novel queries assigned to old classes are 41.33\%, 39.95\%, and 11.54\%. In the opposite direction, 0.58\%, 0.47\%, and 2.85\% of old queries are assigned to novel classes.

\paragraph{A fixed mixing weight.}
The adaptive rule fixes $\nu_W$ and varies $\beta_k$ with $N_k$.
The fixed rule uses $(1-\beta_0)S_k/N_k+\beta_0 C_W$ with the same
$\beta_0$ for every class in a dataset. We select $\beta_0$ by the
held-out base-class procedure of Eq.~\eqref{eq:4}, replacing the
adaptive covariance by the fixed rule. We test 49 equally spaced logits
from $-\log(10^6)$ to $\log(10^6)$, refine the best grid value between
its neighbors and also test $\beta_0=1$. The selected values are 0.6850
on C100, 0.7457 on Tiny, 0.5467 on IN100 and 0.9669 on CUB.

\paragraph{Nested subsets.}
For each full batch we permute the sorted image identifiers using seeds
76001, 76002 and 76003. For each permutation the first
$\lfloor f|U_t|\rfloor$ images form the subset at fraction
$f\in\{0.25,0.50\}$. We recompute $N_k$, the mean and the scatter
from the retained images with their original $r_{ik}$. Both rules use
the same subsets. We average over the three draws at each reduced
fraction, then equally over stages, runs and datasets. We evaluate the
full batch once for each stage and run.

Table~\ref{tab:D4} lists the adaptive result first in each pair. Accuracies are percentages and NLL is in nats per dimension. We compute the differences in Figure~\ref{fig:4} before rounding.

\begin{table}[!t]
\centering
\caption{Adaptive and fixed weighting with fewer support images.}
\label{tab:D4}
\small
\begin{tabular*}{\linewidth}{@{\extracolsep{\fill}}lcccc@{}}
\toprule
Fraction & New & Old & All & NLL \\
\midrule
25\%  & 68.16 / 63.31 & 87.56 / 87.84 & 84.76 / 84.31 & 0.51370 / 0.53840 \\
50\%  & 75.29 / 73.37 & 87.40 / 86.75 & 85.66 / 84.81 & 0.47602 / 0.48227 \\
100\% & 78.60 / 78.48 & 86.94 / 85.12 & 85.73 / 84.13 & 0.44957 / 0.44601 \\
\bottomrule
\end{tabular*}
\end{table}

As support decreases, the weight on $C_W$ increases under the adaptive rule. At quarter support, adaptive weighting improves New by 4.84 points and reduces NLL by 0.02470 nats per dimension (Table~\ref{tab:D4}). At full support, the fixed rule yields a slightly lower NLL, while adaptive weighting improves Old by 1.82 points.

\subsection{Sources and cohort contributions to the final accuracy gap}\label{sec:D.5}

\paragraph{Sources for Table~\ref{tab:1}.}
For PromptCCD~\citep{r25} and Happy~\citep{r1}, we use the results reported by \citet{r2}. For GOAL~\citep{r26} and VC-CGCD~\citep{r27}, we retain the published scores and definitions of Old and New. We rank methods by All. We reproduced VB-CGCD~\citep{r2} with seed 0 and report the mean of three runs for WCGT. The two systems store class distributions in 384 and 768 dimensions, respectively. Table~\ref{tab:D5} compares the complete systems. We compute gaps in percentage points from the displayed scores in Table~\ref{tab:1} and round after averaging over datasets.

\begin{table}[!t]
\centering
\caption{Overall accuracy (\%) at the final stage.}
\label{tab:D5}
\small
\begin{tabular*}{\linewidth}{@{\extracolsep{\fill}}lrrrrr@{}}
\toprule
Method & C100 & Tiny & IN100 & CUB & Mean \\
\midrule
PromptCCD & 55.53 & 50.74 & 63.97 & 50.95 & 55.30 \\
Happy & 60.77 & 54.93 & 78.58 & 54.37 & 62.16 \\
GOAL & 61.50 & 57.20 & 79.30 & 61.90 & 64.98 \\
VC-CGCD & 61.28 & 53.25 & 76.72 & 58.75 & 62.50 \\
VB-CGCD$^{\dagger}$ & 81.49 & 74.29 & 85.00 & 64.76 & 76.39 \\
\textbf{WCGT} & \textbf{84.22} & \textbf{78.25} & \textbf{87.40} & \textbf{75.12} & \textbf{81.25} \\
\midrule
WCGT $-$ VB-CGCD$^{\dagger}$ & $+2.73$ & $+3.96$ & $+2.40$ & $+10.36$ & $+4.86$ \\
\bottomrule
\end{tabular*}
\end{table}

WCGT ranks first outright on 18 of the 20 dataset and stage combinations.
At $S_1$ it ties for first on C100 and ranks third on IN100. Its mean
advantage in All over VB-CGCD at $S_1$ through $S_5$ is 1.65, 2.79, 3.60,
4.39 and 4.86 percentage points, respectively.

\paragraph{Holding each cohort at its initial accuracy.}
Within a dataset, let $n_t$ be the number of queries at $S_5$ from
classes introduced at $S_t$, with $t=0$ for the base classes. Let
$A_{m,t}$ be method $m$'s accuracy on these classes at their first
evaluation, given by All at $S_0$ or New at $S_t$ for $t>0$.
The contribution of cohort $t$ to the gap at these initial accuracies is
\begin{equation}
  g_t=\frac{n_t}{\sum_{s=0}^5 n_s}
       \big(A_{\mathrm{WCGT},t}-A_{\mathrm{VB\text{-}CGCD},t}\big).
  \label{eq:d-first}
\end{equation}
For example, the CUB classes introduced at $S_1$ account for 568 of
5,794 final queries. Their initial gap of 23.59 points contributes
$23.59\times568/5794=2.31$ points to the CUB total.

Table~\ref{tab:D6} pairs the final query counts with the weighted gaps $g_t$ in percentage points.

\begin{table}[!t]
\centering
\caption{Contribution of each cohort at its first evaluation.}
\label{tab:D6}
\small
\begin{tabular*}{\linewidth}{@{\extracolsep{\fill}}llrrrrrrr@{}}
\toprule
Dataset & Quantity & Base & $S_1$ & $S_2$ & $S_3$ & $S_4$ & $S_5$ & Total \\
\midrule
C100 & Queries & 5,000 & 1,000 & 1,000 & 1,000 & 1,000 & 1,000 & 10,000 \\
     & Gap & 0.310 & $-0.500$ & 0.393 & 0.500 & 0.997 & 0.710 & 2.410 \\
Tiny & Queries & 5,000 & 1,000 & 1,000 & 1,000 & 1,000 & 1,000 & 10,000 \\
     & Gap & 0.190 & 0.647 & 0.503 & 0.417 & 0.373 & 1.027 & 3.157 \\
IN100 & Queries & 2,500 & 500 & 500 & 500 & 500 & 500 & 5,000 \\
      & Gap & 0.100 & $-0.040$ & 0.440 & 0.280 & 0.513 & 0.373 & 1.666 \\
CUB & Queries & 2,929 & 568 & 587 & 572 & 568 & 570 & 5,794 \\
    & Gap & 0.693 & 2.313 & 2.370 & 1.542 & 2.531 & 1.933 & 11.381 \\
\midrule
Mean & Gap & 0.323 & 0.605 & 0.926 & 0.685 & 1.104 & 1.011 & 4.654 \\
\bottomrule
\end{tabular*}
\end{table}

Across datasets, $g_0$ contributes 0.32 points and $\sum_{t=1}^5g_t$ contributes 4.33 points. The remaining 0.21 points reflect the net difference in subsequent accuracy changes across all cohorts, including the base classes. On CUB, the initial gaps predict 11.38 points and the final difference is 10.36.

\subsection{Variation across WCGT runs}\label{sec:D.6}

Table~\ref{tab:D7} gives the mean and sample standard deviation across the three WCGT initializations for a common class order, support set, and query gallery. For stage averages we first average the five accuracies within each run. The last row weights the four dataset means equally. Appendix~\ref{sec:D.8} examines changes in class order and support images.

\begin{table}[!t]
\centering
\caption{WCGT accuracy (\%) across three runs.}
\label{tab:D7}
\small
\setlength{\tabcolsep}{3pt}
\begin{tabular*}{\linewidth}{@{\extracolsep{\fill}}lccccc@{}}
\toprule
Dataset & Final All & Final Old & Final New & Mean All & Mean New \\
\midrule
C100 & $84.22\pm0.05$ & $84.86\pm0.02$ & $78.50\pm0.35$ & $86.26\pm0.01$ & $83.24\pm0.05$ \\
Tiny & $78.25\pm0.21$ & $79.25\pm0.22$ & $69.27\pm0.15$ & $82.56\pm0.10$ & $73.49\pm0.61$ \\
IN100 & $87.40\pm0.03$ & $87.34\pm0.01$ & $87.93\pm0.23$ & $90.13\pm0.001$ & $86.93\pm0.02$ \\
CUB & $75.12\pm0.57$ & $75.34\pm0.56$ & $73.16\pm0.63$ & $78.52\pm0.20$ & $73.71\pm0.73$ \\
\midrule
Mean & 81.25 & 81.70 & 77.21 & 84.37 & 79.34 \\
\bottomrule
\end{tabular*}
\end{table}

\subsection{From unseen variation to the ranking of individual queries}\label{sec:D.7}

\paragraph{The ten-image experiment in Figure~\ref{fig:1}.}
We study the novel classes introduced at $S_1$ and $S_3$, with 20
classes each from C100 and IN100 and 40 each from Tiny and CUB. For
each class we use the true support labels to draw ten images without
replacement, repeating the draw three times. The ten centered features
span nine directions in every draw. We remove their span and project
independent same-class queries onto its orthogonal complement. For
comparison we retain the full space, remove a random nine-dimensional
subspace, or remove the span of ten centered examples of another novel
class at the same stage. In the last case we average uniformly over
all other novel classes at that stage.

We center the queries at their own class mean and denote their covariance
in the original feature space by $V_0$. For an orthonormal basis $P$
of the retained space of dimension $p$, set $V=P^\top V_0P$,
$U=\mathcal S(V)$ and $G_j=\mathcal S(P^\top C_jP)$ as in
Section~\ref{sec:4.1}. Write $E_j$ for the matrix of the 75 leading
eigenvectors of $G_j$. We compute
\begin{equation}
  \rho=\frac{\tr V}{\tr V_0},
  \qquad E_{75}(j)=\frac{\tr(E_j^\top V E_j)}{\tr V},
  \qquad L(G_j,U)=\frac{\log\det G_j+\tr(G_j^{-1}U)}{p}.
  \label{eq:d-space}
\end{equation}
The fraction of variance explained by the removed span is $1-\rho$.
The shape loss is defined even for singular $U$ and equals 1 for an
isotropic prediction. We average over draws within each class, classes
within each dataset and finally the four datasets with equal weights.

Table~\ref{tab:D8} expresses retained variance as a percentage of the original variance and $E_{75}$ as a percentage of the retained variance. The shape loss uses all retained directions.

\begin{table}[!t]
\centering
\caption{Within-class variance and prediction loss after projection.}
\label{tab:D8}
\small
\begin{tabular*}{\linewidth}{@{\extracolsep{\fill}}lrrrrrr@{}}
\toprule
Removed span & $p$ & Retained & $E_{75}(W)$ & $E_{75}(T)$ & Loss $W$ & Loss $T$ \\
\midrule
None & 768 & 100.00 & 44.66 & 42.16 & 0.387 & 0.685 \\
Random & 759 & 98.83 & 44.76 & 42.26 & 0.391 & 0.689 \\
Other class & 759 & 96.14 & 44.18 & 41.70 & 0.406 & 0.696 \\
Same class & 759 & 87.00 & 42.21 & 39.72 & 0.459 & 0.799 \\
\bottomrule
\end{tabular*}
\end{table}

The observed span explains 13.00\% of the variance of independent
same-class queries, compared with 1.17\% for a random span
(Table~\ref{tab:D8}). In the remaining 759 directions, $W$ gives lower
shape loss than $T$ in all 120 classes. As an additional control, we
permute the base labels three times, preserving class sizes, and average
the losses after centering within these random groups. The mean loss
is 0.804, compared with 0.799 for $T$ and 0.459 for $W$. The loss for
$W$ is lower than the shuffled-label average for all 120 classes.
Its leading 75 directions capture more variance than those of $T$ for
113 classes. Expressing this gain as a fraction of the original variance
before averaging gives 2.19 percentage points.

\paragraph{The same classes with inferred memberships.}
We next match these 120 classes and their queries to the estimates made
from the full unlabeled batches in Appendix~\ref{sec:D.1}. At fixed
$\nu_W$, replacing $TW$ with $WW$ improves default accuracy for 117
classes and leaves three unchanged. With separate calibration, replacing
$TT$ with $WW$ improves accuracy for 115 and leaves five unchanged.
In this latter comparison 119 classes have lower true-class NLL.
Among those 119, correct acceptance at the 5\% limit rises for 86, stays
unchanged for 24 and falls for nine. Each threshold uses all old queries
in that stage and run.

\paragraph{Direction and likelihood over all five stages.}
Across the 300 novel classes, 291 have higher mean directional log density under $W$ at both strengths (Figure~\ref{fig:d-direction}). We measure direction in all 768 dimensions about the center estimated from soft memberships (Appendix~\ref{sec:B.3}). Full NLL decreases for 299 classes at $\nu_W$ and 292 at $\nu_T$. The mean NLL over current novel queries decreases in all 60 comparisons at each strength.

Table~\ref{tab:D9} gives paired results at $\nu_W$ and $\nu_T$, in that order. The column \emph{Both} counts classes with positive directional gain at both strengths. We report log densities and NLL reductions in nats per dimension and changes in correct acceptance in percentage points.

\begin{table}[!t]
\centering
\caption{Changes in directional prediction, likelihood, and correct acceptance at fixed transfer strength.}
\label{tab:D9}
\small
\setlength{\tabcolsep}{4pt}
\begin{tabular*}{\linewidth}{@{\extracolsep{\fill}}lcccc@{}}
\toprule
Dataset & Directional gain & Both & NLL reduction & $\Delta Q(5\%)$ \\
\midrule
C100  & 0.04815 / 0.02643 & 49/50   & 0.20020 / 0.13051 & $+3.55/-3.61$ \\
Tiny  & 0.03661 / 0.02806 & 100/100 & 0.10371 / 0.07841 & $+3.07/+1.44$ \\
IN100 & 0.03655 / 0.02507 & 50/50   & 0.10299 / 0.07403 & $+4.11/+1.80$ \\
CUB   & 0.02301 / 0.01927 & 92/100  & 0.22627 / 0.21280 & $+20.07/+19.19$ \\
\midrule
Overall & 0.03608 / 0.02470 & 291/300 & 0.15829 / 0.12394 & $+7.70/+4.71$ \\
\bottomrule
\end{tabular*}
\end{table}

\begin{figure}[!t]
  \centering
  \includegraphics[width=0.62\linewidth]{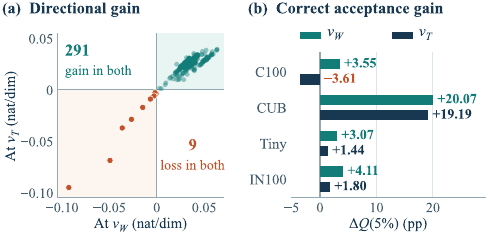}
\caption{Directional gain by novel class and change in correct acceptance at a 5\% false acceptance limit.}
  \label{fig:d-direction}
\end{figure}

CUB has the smallest mean directional gain and the largest gain in correct acceptance at both strengths (Table~\ref{tab:D9}). Equation~\eqref{eq:bc-shift} explains why these gains can differ. A change in the true-class score affects acceptance according to the query's initial margin and the shift in the threshold set by old queries.

\paragraph{Individual decisions in Figure~\ref{fig:5}.}
We compare $TW$ with $WW$ at $S_1$ on CUB with seed 5500. Panel (a) normalizes the histograms separately for the 2,929 old and 568 novel queries. A positive margin coincides with a novel prediction for every query in this run. Of the 586 predictions that change, 353 novel images initially assigned to old classes become correct, 95 old images become incorrect, and 138 images remain incorrect. Both memories already select the true novel candidate for 338 of the 353 corrections.

For panel (b), we select three corrected novel images and one newly misclassified old image. All four share the same best novel class (Loggerhead Shrike) and best old class (Great Grey Shrike) under both estimates. Among 5,712 eligible sets, we choose the one with the smallest range of $D_T$ (9.75), breaking ties by the sorted identifiers of the novel images and then the old image. The four images have zero-based indices 3469, 5550, 3168, and 1715 in the full CUB query gallery of 5,794 images. All four predictions switch from old to novel. The old image moves from first to last by margin and retains a positive margin under $W$. These images illustrate the ordering of margins. Table~\ref{tab:D11} counts distinct novel queries with a reversal at the specified false acceptance limit.

\paragraph{Pairwise ranking and covariance rescaling.}
Table~\ref{tab:D10} sums pair counts over 15 stage and run combinations per dataset. Gains and losses count pairs that switch to the correct and incorrect order, respectively. Ties receive half credit, including three C100 pairs tied under both estimates. We weight the 15 accuracies equally within each dataset and then average across datasets. At $\nu_W$, pairwise accuracy rises from 94.57\% to 97.70\%. The final two columns count comparisons in which $W$ outperforms $T$ and its optimally rescaled version (Appendix~\ref{sec:C.4}).

\begin{table}[!t]
\centering
\caption{Pairwise ranking at $\nu_W$ before and after class-specific rescaling.}
\label{tab:D10}
\small
\setlength{\tabcolsep}{3pt}
\begin{tabular*}{\linewidth}{@{\extracolsep{\fill}}lrrrrrrrr@{}}
\toprule
Dataset & Pairs & Gains & Losses & $T$ & Scaled $T$ & $W$ & $W>T$ & $W>$ scaled $T$ \\
\midrule
C100  & 6,424,866 & 152,812 & 98,471 & 96.79 & 98.34 & 97.85 & 12/15 & 1/15 \\
Tiny  & 2,583,086 & 28,282  & 25,369 & 96.87 & 97.23 & 97.03 & 7/15  & 4/15 \\
IN100 & 1,831,964 & 6,594   & 4,209  & 99.09 & 99.24 & 99.20 & 12/15 & 6/15 \\
CUB   & 755,595   & 92,980  & 10,430 & 85.54 & 95.63 & 96.74 & 15/15 & 15/15 \\
\bottomrule
\end{tabular*}
\end{table}

With a common strength of $\nu_T$, the mean changes in pairwise accuracy from $T$ to $W$ are $-0.62$, $-0.38$, $-0.17$, and $+10.73$ points on C100, Tiny, IN100, and CUB, respectively.

\paragraph{Counting distinct novel instances.}
Table~\ref{tab:D11} connects correct acceptance to Theorem~\ref{thm:rank}. Joint gives the net contribution in percentage points of queries for which both estimates select the correct novel class (Eq.~\eqref{eq:bc-joint}). Positive counts comparisons with $M>F(b)$. We divide $\max\{M-F(b),0\}$ and $|X^*|$ by the total number of novel queries in each stage and run before averaging. For the observed fraction, we count each query in $X$ once if $W$ rejects at least one old query ranked at or above it for the same candidate under $T$ (Eq.~\eqref{eq:bc-events}). Stable further requires that this old query retain its candidate under $W$.

\begin{table}[!t]
\centering
\caption{Correct acceptance and improved ranking at $\nu_W$ with a 5\% false acceptance limit.}
\label{tab:D11}
\small
\setlength{\tabcolsep}{3pt}
\begin{tabular*}{\linewidth}{@{\extracolsep{\fill}}lrrrrrrrrr@{}}
\toprule
& \multicolumn{3}{c}{Correct acceptance} &
\multicolumn{3}{c}{Theorem~\ref{thm:rank}} &
\multicolumn{3}{c}{Improved instances (\%)} \\
\cmidrule(lr){2-4}\cmidrule(lr){5-7}\cmidrule(l){8-10}
Dataset & $T$ (\%) & $W$ (\%) & Joint & $M$ (\%) & $F(b)$ (\%) & Positive & Bound & Observed & Stable \\
\midrule
C100  & 84.95 & 88.50 & $+3.28$  & 88.07 & 87.24 & 12/15 & 1.31 & 15.24 & 15.20 \\
Tiny  & 74.07 & 77.14 & $+0.79$  & 74.62 & 76.47 & 0/15  & 0.00 & 5.39  & 5.38 \\
IN100 & 86.43 & 90.53 & $+1.01$  & 87.44 & 88.73 & 0/15  & 0.00 & 2.51  & 2.51 \\
CUB   & 55.96 & 76.04 & $+18.91$ & 74.76 & 65.03 & 15/15 & 9.73 & 25.31 & 24.38 \\
\bottomrule
\end{tabular*}
\end{table}

On CUB, 25.31\% of novel queries meet the observed condition at $\nu_W$, compared with the 9.73\% lower bound in Figure~\ref{fig:3}. At $\nu_T$ the bound averages 8.40\% on CUB and zero on the other three datasets.

\begin{table}[!t]
\centering
\caption{Final overall accuracy (\%) when each variant builds its own memory.}
\label{tab:D12}
\small
\setlength{\tabcolsep}{3pt}
\begin{tabular*}{\linewidth}{@{\extracolsep{\fill}}lccccrrrrr@{}}
\toprule
Variant & Base & Screen & Group & Write & C100 & Tiny & IN100 & CUB & Mean \\
\midrule
$W$ throughout & $W$ & $W$ & $W$ & $W$ & 82.94 & 77.39 & 85.89 & \textbf{76.81} & 80.76 \\
$I$ throughout & $I$ & $I$ & $I$ & $I$ & 82.71 & 70.18 & 84.15 & 71.59 & 77.16 \\
$I$ at write only & $W$ & $W$ & $W$ & $I$ & 77.58 & 67.55 & 83.52 & 48.56 & 69.30 \\
In-sample screening & $W$ & $W$ & $W$ & $W$ & 81.17 & 75.36 & 84.99 & 69.68 & 77.80 \\
Three initializations & $W$ & $W$ & $W$ & $W$ & 82.34 & 75.75 & 83.55 & 75.16 & 79.20 \\
\midrule
WCGT & $W$ & $W$ & $I$ & $W$ & \textbf{84.22} & \textbf{78.25} & \textbf{87.40} & 75.12 & \textbf{81.25} \\
\bottomrule
\end{tabular*}
\end{table}

\begin{table}[!t]
\centering
\caption{Sensitivity to class order and support sampling.}
\label{tab:D13}
\small
\begin{tabular*}{\linewidth}{@{\extracolsep{\fill}}lrrcr@{}}
\toprule
Dataset & $W$ throughout & WCGT & Final $\Delta$All & Mean $\Delta$New \\
\midrule
C100  & 81.64 & 82.80 & $+1.16\pm1.88$ & $+2.91$ \\
Tiny  & 77.91 & 78.75 & $+0.85\pm0.39$ & $+2.37$ \\
IN100 & 84.95 & 86.47 & $+1.51\pm0.78$ & $+3.41$ \\
CUB   & 77.22 & 75.95 & $-1.27\pm1.74$ & $-2.44$ \\
\midrule
Mean  & 80.43 & 80.99 & $+0.56\pm1.12$ & $+1.56$ \\
\bottomrule
\end{tabular*}
\end{table}

\subsection{Complete streams and sensitivity to class order}\label{sec:D.8}

\paragraph{Which components use the shared covariance?}
Each variant in Table~\ref{tab:D12} builds its own memory from the base stage onward. The variant using $I$ throughout uses its own calibrated $\nu_I$. All other variants use $\nu_W$, including the one that uses $I$ only to store novel classes. By default we screen on held-out folds and initialize weighted $K$-means 20 times. WCGT uses the same configuration on all four datasets. Its mean final All accuracy exceeds that of $W$ throughout by 0.49 points and that of $I$ throughout by 4.09 points.

On CUB, grouping with $W$ yields higher final accuracy. Averaged over five stages, the fraction of novel queries assigned to another novel class is 9.06\% with $W$ throughout and 12.66\% with WCGT. The fraction assigned to an old class is similar (13.84\% and 13.62\%). Across the four datasets, WCGT gains 6.76 points in final New over $I$ throughout. Errors assigning novel queries to old classes fall by 5.58 points and errors assigning them to other novel classes fall by 1.18 points.

\paragraph{Screening and grouping.}
Across datasets, the fraction of true novel support images retained by
WCGT ranges from 84.62\% to 93.52\%, averaged over stages and runs.
The fraction of old images in its candidate pool ranges from 0.86\% to
7.11\%. To test out-of-fold scoring, we retain the five provisional
models but rotate the assignment of scoring folds so each example is
scored by a model that saw it during fitting. At $S_1$ on CUB, with
$W$ throughout, the fraction of novel support images retained rises
from 93.20\% to 100\%. At the same time, the fraction of old images in
the pool rises from 8.63\% to 49.70\%.

Relative to $W$ throughout, in-sample screening costs 2.96 points of
mean final All. Reducing the number of weighted $K$-means initializations
from 20 to three costs 1.56 points and increases both grouping error
rates on every dataset. Changing only the shared covariance used to
store novel classes from $W$ to $I$ costs 11.45 points. These changes
include the downstream effects of the altered histories.

\paragraph{Resampling class orders and support images.}
We draw three new class orders and corresponding support sets per dataset, keeping the encoder, initial memory, and query gallery fixed. Within each pair, WCGT and the variant using $W$ throughout share the inputs, initialization, and first-stage screening probabilities. Each then builds its own history. Table~\ref{tab:D13} reports final All in percent and paired differences in percentage points. We average New over the five stages. For the last row we average the paired differences across datasets within each draw, then compute the mean and sample standard deviation across draws.

As in Table~\ref{tab:2}, WCGT improves mean final All on C100, Tiny, and IN100, and grouping with $W$ performs better on CUB. The four-dataset gain averages $0.56\pm1.12$ points across the three draws. Relative to $W$ throughout, WCGT reduces the fraction of same-class pairs split across groups from 19.60\% to 17.45\% and the fraction of within-group pairs from different classes from 33.55\% to 25.83\%.

\subsection{Following the same novel classes across stages}\label{sec:D.9}

Each row in Figure~\ref{fig:6}(b) tracks the same query images with the
same class mapping from discovery onward. The diagonal gives the New
curve in panel (a). From $S_3$ to $S_4$ the two diagonal entries fall
from 81.26\% to 75.41\%, a difference of 5.85 points between successive
cohorts. The cohort introduced at $S_3$ falls from 81.26\% to 80.42\%
over this interval, a drop of 0.84 points.

\paragraph{Which classes replace a correct prediction?}
At each transition to $S_t$, for $t=2,\ldots,5$, we compare predictions on all queries from cohorts $1,\ldots,t-1$. Across four datasets and three runs, 73,059 of the 92,235 comparisons start with a correct label. Of these, 829 change to an incorrect label, comprising 282 on C100, 274 on Tiny, 87 on IN100, and 186 on CUB. Every replacement belongs to a class added at $S_t$. No incorrect prediction becomes correct. This pattern follows from the fixed encoder and memory entries. Previously stored classes retain their scores, and newly added classes can outscore them (Appendix~\ref{sec:B.4}).

\paragraph{How much of the initial advantage persists?}
Table~\ref{tab:D14} follows the four novel cohorts with at least one evaluation after discovery. Each variant uses its own history and mappings. For each cohort, we measure accuracy at discovery and at $S_5$ and compute the change in percentage points. We weight cohorts equally within each dataset, then average over the four datasets.

\begin{table}[!t]
\centering
\caption{Accuracy on the same novel classes at discovery and at the final stage.}
\label{tab:D14}
\small
\setlength{\tabcolsep}{3pt}
\begin{tabular*}{\linewidth}{@{\extracolsep{\fill}}lrrrrrrrrr@{}}
\toprule
& \multicolumn{3}{c}{$I$ throughout} & \multicolumn{3}{c}{$W$ throughout}
& \multicolumn{3}{c}{WCGT} \\
\cmidrule(lr){2-4}\cmidrule(lr){5-7}\cmidrule(l){8-10}
Dataset & First & Final & Change & First & Final & Change & First & Final & Change \\
\midrule
C100  & 82.86 & 80.65 & $-2.21$ & 80.83 & 78.62 & $-2.22$ & 84.42 & 82.08 & $-2.35$ \\
Tiny  & 62.52 & 61.40 & $-1.12$ & 71.84 & 70.25 & $-1.59$ & 74.55 & 72.27 & $-2.28$ \\
IN100 & 84.52 & 81.47 & $-3.05$ & 84.00 & 82.67 & $-1.33$ & 86.68 & 85.23 & $-1.45$ \\
CUB   & 73.46 & 68.36 & $-5.10$ & 76.62 & 73.51 & $-3.11$ & 73.85 & 71.15 & $-2.71$ \\
\midrule
Mean & 75.84 & 72.97 & $-2.87$ & 78.32 & 76.26 & $-2.06$ & 79.88 & 77.68 & $-2.20$ \\
\bottomrule
\end{tabular*}
\end{table}

On these same cohorts, WCGT averages 79.88\% at discovery and 77.68\% at $S_5$. Its lead over the variant using $W$ throughout is 1.56 percentage points at discovery and 1.42 points at the final stage. Its lead over the variant using $I$ throughout grows from 4.04 to 4.71 points.
\par\endgroup

\end{document}